\documentclass[11pt,letterpaper]{article}
\usepackage[T1]{fontenc}
\usepackage[utf8]{inputenc}
\usepackage{amsmath,amsthm,mathtools}
\usepackage{newpxtext,newpxmath}
\usepackage[letterpaper,margin=1in]{geometry}
\usepackage{microtype,enumitem,booktabs,xcolor}
\usepackage{tikz}
\usetikzlibrary{calc,positioning,arrows.meta,shapes.misc,backgrounds}
\usepackage{algorithm}
\usepackage[noend]{algpseudocode}
\usepackage{aliascnt}
\usepackage[colorlinks=true,hypertexnames=false,linkcolor=blue!45!black,citecolor=blue!45!black,urlcolor=blue!45!black]{hyperref}
\usepackage[capitalise,noabbrev]{cleveref}
\usepackage{parskip}

\newtheoremstyle{plain}{0.7em plus 0.2em minus 0.1em}{0.7em plus 0.2em minus 0.1em}{\itshape}{}{\bfseries}{.}{5pt plus 1pt minus 1pt}{}
\newtheoremstyle{definition}{0.7em plus 0.2em minus 0.1em}{0.7em plus 0.2em minus 0.1em}{\normalfont}{}{\bfseries}{.}{5pt plus 1pt minus 1pt}{}
\theoremstyle{plain}
\newtheorem{theorem}{Theorem}[section]
\newtheorem*{informaltheorem}{Theorem}
\newaliascnt{lemma}{theorem}
\newtheorem{lemma}[lemma]{Lemma}
\aliascntresetthe{lemma}
\newaliascnt{proposition}{theorem}
\newtheorem{proposition}[proposition]{Proposition}
\aliascntresetthe{proposition}
\newaliascnt{corollary}{theorem}
\newtheorem{corollary}[corollary]{Corollary}
\aliascntresetthe{corollary}
\theoremstyle{definition}
\newaliascnt{definition}{theorem}

\aliascntresetthe{definition}

\newcommand{\E}{\mathbb{E}}
\renewcommand{\P}{\mathbb{P}}
\newcommand{\R}{\mathbb{R}}
\newcommand{\hR}{\widehat R}
\newcommand{\tR}{\widetilde R}
\newcommand{\cL}{\mathcal{L}}
\newcommand{\cA}{\mathcal{A}}

\newcommand{\cE}{\mathcal{E}}
\newcommand{\cT}{\mathcal{T}}
\newcommand{\cP}{\mathcal{P}}
\newcommand{\Dec}{\mathsf{Dec}}
\newcommand{\lberr}{\mathrm{lberr}}
\newcommand{\clip}{\mathrm{clip}}
\newcommand{\all}{\mathrm{all}}
\newcommand{\grid}{\Gamma}

\newcommand{\seq}{S}         
\newcommand{\risk}{R}        
\newcommand{\score}{R}       
\newcommand{\pred}{v}        
\newcommand{\capn}{C}        
\newcommand{\gram}{G}        
\newcommand{\sched}{W}       
\newcommand{\Mgrid}{M}       
\newif\ifcapaddition
\newlength{\capshadewidth}
\newlength{\capnumberwidth}
\AtBeginDocument{\setlength{\capshadewidth}{\linewidth}}
\algrenewcommand\alglinenumber[1]{%
  \ifcapaddition
    \settowidth{\capnumberwidth}{{\footnotesize #1:}}%
    \rlap{\hspace{\dimexpr\capnumberwidth-1.2em\relax}%
      \smash{\color{black!15}\rule[-0.25\baselineskip]{\capshadewidth}{\baselineskip}}}%
  \fi
  {\footnotesize #1:}}

\usepackage[normalem]{ulem}

\title{Adaptive Data Analysis Beyond the Privacy Barrier}
\author{%
  \begin{minipage}[t]{0.45\textwidth}
    \centering
    Florian E. Dorner\\
    \normalsize Max Planck Institute for Intelligent Systems, Tübingen; ETH Zürich
  \end{minipage}%
  \hspace{0.04\textwidth}%
  \begin{minipage}[t]{0.45\textwidth}
    \centering
    Moritz Hardt\\
    \normalsize Max Planck Institute for Intelligent Systems, Tübingen; Tübingen AI Center
  \end{minipage}%
}
\date{}

\begin{document}
\begin{titlepage}
\maketitle
\thispagestyle{empty}

\begin{abstract}
\normalsize
\noindent
Researchers reuse datasets extensively, leading to the problem of adaptive data analysis: subsequent interactions with the data depend on earlier ones. This feedback loop invalidates classical statistical guarantees. A powerful connection with differential privacy brings provable guarantees to adaptive data analysis through noise addition. However, these methods necessarily introduce error that scales polynomially with the number of queries, a consequence of lower bounds for differential privacy. This privacy barrier is where progress in adaptive data analysis has been stuck for years.

In this work, we prove new guarantees for adaptive data analysis that, in certain regimes, match non-adaptive lower bounds up to polylogarithmic factors. In the benchmark setting of Blum and Hardt, the goal is to estimate the risk of the best model in an adaptively chosen sequence of $k$ models. For $n$ test points, we give a deterministic algorithm with error $O(\log^{3/2}(n)\sqrt{\log(kn)/n})$, matching the non-adaptive lower bound up to polylogarithmic factors. By a reduction, this yields an algorithm that answers $\tilde\Omega(\sqrt{n})$ queries in the general adaptive data analysis setting with $\tilde O(1/\sqrt{n})$ error.

This result is counterintuitive for two reasons: First, it is a deterministic algorithm, in contrast with all existing strong guarantees for the adaptive setting, which use randomization. Second, it matches the statistical error rate for a single query at $\tilde\Omega(\sqrt{n})$ queries. Unlike existing methods, our approach sidesteps lower bounds by not requiring accuracy on the full sample: It splits the sample into logarithmically many blocks and only one of them needs to accurately estimate population risk, while the other blocks absorb adaptivity.

\end{abstract}
\end{titlepage}

\section{Introduction}

Most data analysis is adaptive: each step depends on the results of earlier steps. A scientist picks the next hypothesis after testing the last one. An engineer tunes a model against a benchmark incrementally one evaluation at a time. This closed loop between analyst and data invalidates classical statistical guarantees, risking false discoveries and questioning benchmark numbers.

Classical statistical guarantees, like those that follow from Hoeffding’s bound, assume the problem away: If we fix $k$ bounded functions and then draw $n$ i.i.d. samples from a distribution, each sample mean will agree with the corresponding population mean up to an error of $O(\sqrt{\log(k)/n})$. In contrast, when observing sample means, we can adaptively choose $k$ bounded functions so that sample and population mean differ by at least $\Omega(\sqrt{k/n}).$ This stark contrast between non-adaptive and adaptive guarantees motivates the research area of adaptive data analysis~\cite{DFHPRR15b,DFHPRR15c}.

Most results in adaptive data analysis run through a connection with differential privacy: If a statistical method is differentially private, its accuracy on the sample carries over to the population, even in the adaptive setting~\cite{DFHPRR15a}. Noise addition techniques from differential privacy therefore give adaptive guarantees. Building on this connection, there are estimators that achieve error $\tilde O(k^{1/4}/\sqrt n)$ for $k$ adaptively chosen queries~\cite{BNSSSU16}. Unfortunately, for $k=n^{\epsilon},$ this bound no longer matches the non-adaptive rate of $n^{-1/2}.$

Blum and Hardt~\cite{BH15} study the benchmarking setting where an analyst submits $k$ models one at a time, and after each one the algorithm uses $n$ holdout samples to report the risk of the best model so far. The \emph{leaderboard error} is the largest gap between a reported score and this risk. Here, the best upper bound on the leaderboard error is $O(n^{-2/5}\log(k)^{2/5}\log(kn)^{1/5})$~\cite{Har17}, allowing~$k$ to be much larger than in the general adaptive setting. However, the dependence on $n$ is still far from the non-adaptive bound. In fact, any further improvement in the benchmark setting would, by reduction, also lead to an improvement in the general setting in the regime where $k=O(\sqrt{n})$~\cite{Har17}. Moreover, any such improvement would have to come from a counterintuitive algorithm whose estimates are close to the population mean but far from the sample mean at the same time~\cite{Har17, NSSSU18}. This wouldn’t naturally be true for any differentially private algorithm, since privacy makes sample and population means agree on the queries asked, so an estimate close to one is also close to the other. This ``privacy barrier’’ is where adaptive analysis has been stuck for a decade. 

\subsection{Our contributions}

In this work, we give the first algorithms that circumvent the privacy barrier, giving adaptive guarantees that match the non-adaptive lower bounds up to polylogarithmic factors, for any $k$ in the benchmark setting and for up to $\tilde\Omega(\sqrt n)$ queries in general.

\begin{informaltheorem}[Benchmarks, informal version of \cref{thm:main}]
For every distribution and every adaptive analyst making $k\ge2$ submissions, the cascade on $n$ samples has leaderboard error $\tilde O(\sqrt{\log(k)/n})$ with high probability, where $\tilde O$ hides factors polylogarithmic in $n$.
\end{informaltheorem}

The same algorithm answers general statistical queries via a reduction of Hardt~\cite{Har17} that turns leaderboard error $\varepsilon$ into $\Omega(1/\varepsilon)$ queries with error $O(\varepsilon)$.

\begin{informaltheorem}[Adaptive data analysis, informal version of \cref{cor:ada}]
A deterministic algorithm holding $n$ samples answers $\tilde\Omega(\sqrt n)$ adaptively chosen statistical queries with error $\tilde O(1/\sqrt n)$ with high probability.
\end{informaltheorem}

Our algorithm is the first to avoid existing lower bounds by giving accurate population estimates while empirical risk, computed on the full sample, no longer tracks the population risk.
This conceptual departure from previous work promises further progress in adaptive data analysis.

\subsection{Key idea}
Blum and Hardt~\cite{BH15} introduced the Ladder algorithm. The Ladder updates its score when the empirical risk of a submitted model is below the previous best by some margin $\lambda>0.$ With margin $\lambda$, the Ladder changes its score at most $1/\lambda$ times, assuming a bounded loss function. A description-length argument then gives holdout error of order $\sqrt{\log(kn)/(\lambda n)}$, and the leaderboard error is about $\lambda$ plus this holdout error; balancing the two yields a $n^{-1/3}$ rate, which can be further improved to $n^{-2/5}$ via noise addition~\cite{Har17}. Our approach, \emph{the cascade}, retains the margin-based publishing mechanism of the deterministic ladder, but instead splits the holdout set into a chain of blocks. It then ensures that its candidate scores stay close to the empirical risk on the top block, while information leakage is mostly absorbed by other blocks. This lets us keep the holdout error at order $\lambda$, which can be chosen at the non-adaptive rate, up to polylogarithmic factors.

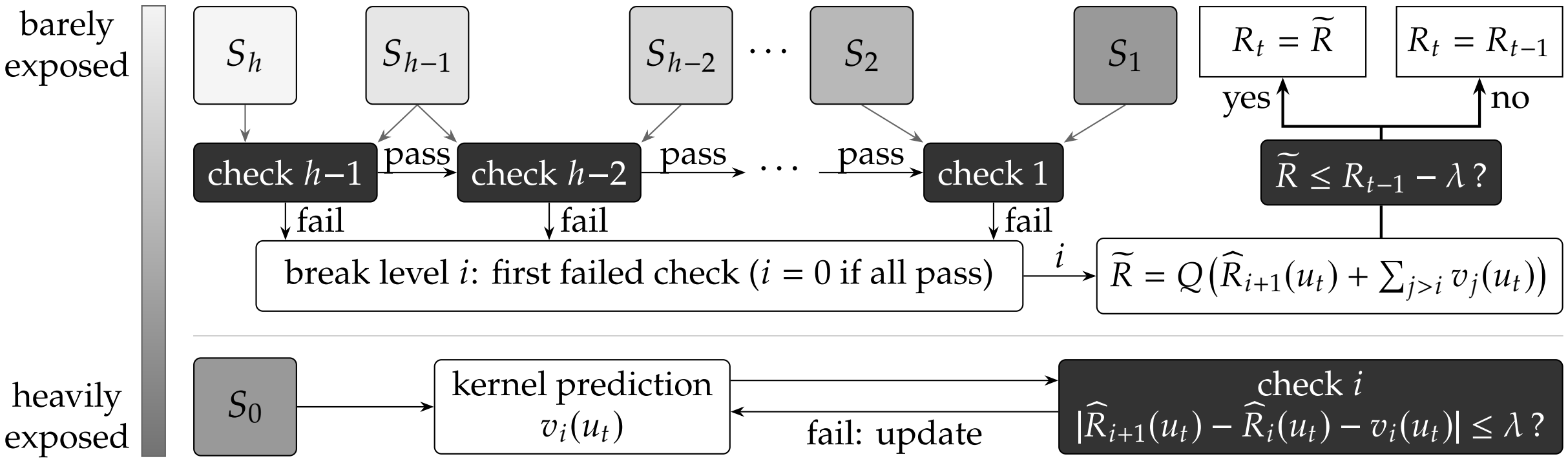
\begin{figure}[!t]
\centering
\def\ychain{-1.25}
\begin{tikzpicture}[
  blk/.style={draw, rounded corners=2pt, minimum width=1.05cm, minimum height=1.0cm, font=\normalsize},
  box/.style={draw, fill=white, rounded rectangle, minimum height=0.72cm, font=\small, align=center, inner xsep=4pt, inner ysep=3pt},
  chk/.style={draw, fill=black!80, text=white, rounded corners=2pt, minimum height=0.6cm, font=\small, inner xsep=4pt},
  lab/.style={font=\small, align=center, inner sep=1pt, text depth=0.25ex},
  arr/.style={-{Stealth[length=4pt]}}]
\node[chk] (c1) at (8.88,-2.45) {check $1$};
\node[chk] (c2) at (4.33,-2.45) {check $h{-}2$};
\node[chk] (c3) at (1.63,-2.45) {check $h{-}1$};
\node[blk, fill=black!40] (S1) at (10.23,\ychain) {$S_1$};
\node[blk, fill=black!28] (S2) at (7.53,\ychain) {$S_2$};
\node[blk, fill=black!16] (Sh2) at (5.68,\ychain) {$S_{h-2}$};
\node[blk, fill=black!10] (Sh1) at (2.98,\ychain) {$S_{h-1}$};
\node[blk, fill=black!4, anchor=west] (Sh) at (c3.west |- 0,\ychain) {$S_h$};
\node at ($(S2.west)!0.5!(Sh2.east)$) {$\cdots$};
\draw[arr, black!60] (S2.south) -- (c1.north west);
\draw[arr, black!60] (S1.south) -- (c1.north east);
\draw[arr, black!60] (Sh1.south) -- (c2.north west);
\draw[arr, black!60] (Sh2.south) -- (c2.north east);
\draw[arr, black!60] (Sh1.south) -- (c3.north east);
\draw[arr, black!60] (Sh.south) -- (Sh.south |- c3.north);
\node (cdots) at ($(c2.east)!0.5!(c1.west)$) {$\cdots$};
\draw[arr] (c3) -- node[above, lab]{pass} (c2);
\draw[arr] (c2) -- node[above, lab]{pass} (cdots);
\draw[arr] (cdots) -- node[above, lab]{pass} (c1);
\path let \p1=(c3), \p2=(c1), \p3=(S1.south), \p4=(c1.north), \p5=(c1.south) in node[draw, rounded corners=2pt, font=\small, align=center, minimum height=0.72cm, minimum width={\x2-\x1+0.6cm}, anchor=north] (brk) at ({(\x1+\x2)/2},{\y5-(\y3-\y4)})
  {break level $i$: first failed check ($i=0$ if all pass)};
\draw[arr] (c3.south) -- node[right=2pt,lab]{fail} (c3 |- brk.north);
\draw[arr] (c2.south) -- node[right=2pt,lab]{fail} (c2 |- brk.north);
\draw[arr] (c1.south) -- node[right=2pt,lab]{fail} (c1 |- brk.north);
\node[draw, rounded corners=2pt, font=\small, align=center, minimum height=0.72cm, anchor=west] (cand) at (9.93,0 |- brk)
  {$\tR=Q\bigl(\hR_{i+1}(u_t)+\sum_{j>i}\pred_j(u_t)\bigr)$};
\draw[arr] (brk.east) -- node[above, lab]{$i$} (cand.west);
\begin{scope}[outcome/.style={draw, minimum height=0.72cm, minimum width=1.7cm, font=\small, align=left, text width=42.5pt, inner xsep=2pt}]
\node[outcome, anchor=north east] (rep) at (cand.east |- S1.north) {$\score_t=\score_{t-1}$};
\node[outcome, align=center, anchor=north east] (rec) at ($(rep.north west)+(-0.3,0)$) {$\vphantom{\score_{t-1}}\smash[t]{\score_t=\tR}$};
\end{scope}
\path let \p1=(rec.south), \p2=(rep.south) in coordinate (split) at ({(\x1+\x2)/2},\y1-0.5cm);
\node[chk] (pchk) at (split |- c1) {$\tR\le\score_{t-1}-\lambda$\,?};
\draw[thick] (cand.north -| split) -- (pchk.south);
\draw[thick] (pchk.north) -- (split);
\draw[thick, -{Stealth[length=5pt]}] (split) -| node[pos=0.75, left=2pt, lab]{yes} (rec.south);
\draw[thick, -{Stealth[length=5pt]}] (split) -| node[pos=0.75, right=2pt, lab]{no} (rep.south);
\coordinate (checksep) at ($(cand.south)+(0,-0.22)$);
\draw[black!25, line width=0.3pt] (Sh.west |- checksep) -- (cand.east |- checksep);
\begin{scope}[
  box/.style={draw, rounded corners=2pt, minimum height=0.9cm, font=\small, align=center, inner xsep=5pt, inner ysep=3pt},
  lab/.style={font=\small, inner sep=1pt},
  arr/.style={-{Stealth[length=4pt]}}]
\node[box, fill=black!40, minimum width=1.05cm, minimum height=1.0cm, font=\normalsize, anchor=north] (inputs) at ($(Sh.center |- checksep)+(0,-0.22)$) {$S_0$};
\node[box, right=1.4cm of inputs] (pred)
  {kernel prediction\\$\pred_i(u_t)$};
\node[box, fill=black!80, text=white, anchor=east] (check) at (cand.east |- pred)
  {check $i$\\$|\hR_{i+1}(u_t)-\hR_i(u_t)-\pred_i(u_t)|\le\lambda$\,?};
\draw[arr] (inputs) -- (pred);
\draw[arr] ($(pred.east)+(0,0.27)$) -- ($(check.west)+(0,0.27)$);
\draw[arr] ($(check.west)+(0,-0.05)$)
  -- node[below=1pt,lab]{fail: update} ($(pred.east)+(0,-0.05)$);
\end{scope}
\coordinate (legtop) at (0.28,0 |- Sh.north);
\coordinate (legbot) at (0.28,0 |- inputs.south);
\shade[top color=black!4, bottom color=black!55, draw=black!60] ($(legtop)+(-0.12,0)$) rectangle ($(legbot)+(0.12,0)$);
\node[lab, anchor=north east] at ($(legtop)+(-0.2,0)$) {barely\\exposed};
\node[lab, anchor=south east] at ($(legbot)+(-0.2,0)$) {heavily\\exposed};
\end{tikzpicture}
\caption{The cascade. Starting at $i=h-1$, level $i$ checks whether the prediction $\hR_{i}(u_t) + \pred_i(u_t)$ and empirical risk $\hR_{i+1}(u_t)$ deviate by more than $\lambda$. If so, the chain breaks, and $\pred_i$ is updated, using a kernel computed on $S_0$. Otherwise, the check passes and we continue at level $i-1$. If the chain broke at level $i$, the candidate $\tR$ is computed from  $\hR_{i+1}(u_t)+\sum_{j>i}\pred_j(u_t)$. Failed checks become rare up the chain, so $\hR_h$ is rarely used directly to compute the candidate, leaving $S_h$ barely exposed.}
\label{fig:chain}
\end{figure}

As shown in \cref{fig:chain}, the cascade splits the holdout set into a reference block $S_0$ and a chain of blocks $S_1,\dots,S_h$, where $h=O(\log(n))$. We write $\hR_i$ for the empirical risk on $S_i$ and initialize predictions $v_i(u) = 0$. For each submitted model with loss function $u_t$, we go through the chain starting at the \emph{top level} $h-1$. 
Level $i$ of the chain checks whether the absolute value of the prediction residual $|\hR_{i+1}(u_t)-\hR_i(u_t)-\pred_i(u_t)|$ is at most $\lambda$. If the check succeeds, we go down a level, decreasing $i$ by one. If it fails, the chain \emph{breaks} and we do a \emph{correction}, updating the prediction function $\pred_i$ by a kernel perceptron rule:  $\pred_i(u)\gets\pred_i(u)+\frac\lambda2sK(u,u_t)$, where $s$ is the sign of the residual and the kernel $K(u,u')=\frac1{|S_0|}\sum_{z\in S_0}u(z)u'(z)$ measures model similarity on $S_0$. After the chain has reached level $i=0$, or has broken at level $i$, we compute the candidate score $\tR=Q\bigl(\hR_{i+1}(u_t)+\sum_{j>i}\pred_j(u_t)\bigr)$, with $Q$ rounding scores to a grid of width $\lambda/8$. Similar to the Ladder, candidates are only published if they beat the current score by $\lambda$.

\paragraph{Proof Sketch.}
The cascade's candidate $\tR$ is constructed to always be within $h\lambda$ of the empirical risk $\hR_h$ on the top block $S_h$. Thus, only $\hR_h$ needs to accurately track the population risk (\cref{sec:certify}). 
The proof shows that adaptivity is progressively filtered up the chain. While $S_1$ may be heavily exposed, the blocks above it directly influence the output only through increasingly rare corrections. The kernel computed on $S_0$ lets the learned corrections transfer from previously corrected models to similar new ones. A perceptron mistake bound together with a counting argument controls the number of corrections (\cref{sec:mistake,sec:counting}).  This number shrinks by a constant factor per level, leaving $S_h$ sufficiently protected to remain accurate for $h=O(\log n)$. 
As the cascade's scores track $S_h$, its outputs can remain accurate while strongly deviating from the empirical risk on the whole holdout set $S$. 

Like the Ladder's holdout set, $S_1$ is exposed to roughly $1/\lambda$ score changes, but it never needs to be accurate: if a model overfits $S_1$, this is either corrected by $\pred_1$, or a check fails and $S_1$ is not used for the candidate score. The remaining blocks $S_2,\dots,S_h$ are exposed only through adjacent checks and corrections. They directly influence the candidate only when the chain breaks at an adjacent level. Otherwise, only the outcome of the corresponding checks is revealed. 
Concretely, the number of corrections decreases geometrically along the chain (\cref{prop:nocap}) with high probability. Thus, for $h=O(\log n)$ levels, the final block $S_h$ directly influences the candidate at most once. It thus remains accurate on all submitted models (\cref{prop:lastblock}). Each level contributes at most about $\lambda$ to the error, so the total error is $O(h\lambda)$ (\cref{lem:accuracy}). Since each block contains about $n/h$ samples, we can take $\lambda$ of order $\sqrt{\log(kn)/(n/h)}$
and hence
\begin{equation}\label{eq:rate_main}\nonumber
h\lambda
= O\!\left(
\sqrt{\frac{h^3\log(kn)}{n}}
\right)
= O\!\left(
(\log n)^{3/2}\sqrt{\frac{\log(kn)}{n}}
\right).
\end{equation}

Learning the disagreement between the $\hR_i$ is essential to show that failed checks are rare. With raw checks $|\hR_{i+1}-\hR_i|\le\lambda$, an analyst could make the check at level~1 fail on many similar models by exploiting a single unlikely deviation between $S_1$ and $S_2$.  Instead, each correction at level $i$ teaches $\pred_i$ the observed deviation for all models that are similar on $S_0$, so one deviation cannot cause many failures.
For this similarity-based update to generalize beyond $S_0$, it suffices that similarities on $S_0$ approximately agree with their population counterparts on the models that trigger corrections. Concentration on $S_0$ gives this guarantee for any fixed collection of models (\cref{lem:reference}). A perceptron mistake bound then implies that repeated failures would require an increasingly unlikely pattern in the pair $(S_i,S_{i+1})$ (\cref{lem:mistake,lem:energy}). Although the relevant models are chosen adaptively, from the view of any fixed level, only a controlled number of interaction histories can arise (\cref{lem:replay}), so union bounds extend the guarantees to the adaptive setting.

For adaptive statistical queries (\cref{cor:ada}), a variant of the shifted query reduction~\cite{Har17} turns a leaderboard algorithm with error $\varepsilon$ into an algorithm that answers $\Omega(1/\varepsilon)$ adaptively chosen statistical queries with error $O(\varepsilon)$, using only the published scores. Applied to the cascade with $k=n$ rounds, this gives $\Omega(\sqrt n/\log^2n)$ queries with error $O(\log^2n/\sqrt n)$.

\subsection{Related work} Dwork, Feldman, Hardt, Pitassi, Reingold and Roth~\cite{DFHPRR15a, DFHPRR15c} initiated the study of adaptive data analysis and showed that sample-accurate differentially private answers to adaptive queries remain accurate on the population. Hardt and Ullman~\cite{HU14} gave cryptographic lower bounds for adaptive data analysis. The transfer from privacy to generalization was later sharpened~\cite{BNSSSU16} and simplified~\cite{JLNRSS20}. Description-length~\cite{BH15,DFHPRR15b}, compression-based~\cite{CLNRW16}, information-theoretic~\cite{RZ16} and subsampling~\cite{FRR20,Bla23} arguments give other routes to generalization; our counting lemma is a description-length argument localised to a pair of blocks. Thresholdout and SparseValidate~\cite{DFHPRR15b} use holdout checks to provide noisy corrections or deterministic validation bits, respectively; Guess and Check~\cite{RRSSTW20} validates heuristic estimates and confidence intervals. The cascade iterates this idea along a chain of blocks and learns corrections that keep failures rare, so that, as in private query release~\cite{RR10,HR10,GRU12}, information leakage is controlled by an online learner's mistakes. Each level runs a kernel perceptron~\cite{AIBR64,FS99}. Our mistake bound is a quadratic potential argument~\cite{SSS07} with a regularised Gram matrix~\cite{CCG05}.
Lower bounds include computational hardness~\cite{HU14,SU15}, information-theoretic bounds~\cite{SU15,NSSSU18,LT24} and limits for deterministic mechanisms~\cite{CKMSS26}, the latter two of which we discuss in \cref{sec:ada}. Model similarity~\cite{MMSHR19}, many classes~\cite{FFH19} and restricted analysts~\cite{ZH19} help explain why holdout reuse has limited impact in practice. Our guarantee requires no such assumptions. 

\Cref{sec:setting} states the setting and the main result, and \cref{sec:algorithm} describes the algorithm. \Cref{sec:mainproof} reduces the proof to two high-probability events, which \cref{sec:mistake,sec:counting} establish via the mistake bound and the counting argument, and \cref{sec:ada} derives the consequence for adaptive data analysis.

\section{Setting and main result}\label{sec:setting}

Let $Z$ be a data domain and $D$ an unknown distribution over $Z$. We represent a model by an arbitrary loss function $u\colon Z\to[0,1]$, where $u(z)$ is its loss on a data point $z$. The \emph{risk} of $u$ is $\risk_D(u)=\E_{z\sim D}u(z)$, and $\risk_\seq(u)=\frac1{|\seq|}\sum_{z\in \seq}u(z)$ is its empirical risk on a finite sample $\seq$.

In the \emph{adaptive leaderboard}~\cite{BH15}, a leaderboard algorithm holds a sample $S\sim D^n$ of $n$ independent data points. An analyst, who may know $D$, holds coins $\omega$ independent of $S$. For $t=1,\dots,k$, the analyst submits a model $u_t=A_t(\omega,\score_1,\dots,\score_{t-1})$, and the algorithm replies with a score $\score_t\in[0,1]$, which may depend on $S$ and $u_1,\dots,u_t$. The \emph{leaderboard error} is
\[
\lberr(\score_1,\dots,\score_k)=\max_{1\le t\le k}\,\Bigl|\score_t-\min_{1\le j\le t}\risk_D(u_j)\Bigr|\, .
\]
\begin{theorem}[Main result]\label{thm:main}
There is a universal constant $C>0$ such that the following holds for all $n\ge3$, $k\ge1$ and $\beta\in(0,1]$. For every distribution $D$ and every analyst submitting $k$ adaptively chosen models, the deterministic cascade (\cref{alg:cascade}), run on a sample $S\sim D^n$ has
\[
\lberr(\score_1,\dots,\score_k)\ \le\ C(\log m)^{3/2}\sqrt{\frac{\log(2kn/\beta)}n}
\]
with probability at least $1-\beta$ over the sample and the analyst's coins, where  $m=\min(k,n)+1$.
\end{theorem}

For fixed $\beta$, the bound exceeds the non-adaptive rate $\sqrt{\log(2k)/n}$ by a factor $(\log m)^{3/2}$ and a factor $\sqrt{\log(2kn)/\log(2k)}$, up to constants. The first comes from the cascade using $h=O(\log m)$ data blocks: errors accumulate along the chain of blocks, costing $h$, and each block has about $n/h$ points, which costs $\sqrt h$. The second comes from counting transcripts: the publishing grid has $O(1/\lambda)$ scores, which adds $\log(1/\lambda)=O(\log n)$ to $\log(2k)$ under the square root. \Cref{sec:mainproof} proves the theorem through a more precise guarantee (\cref{prop:internal}).  

\section{The cascade}\label{sec:algorithm}
The cascade is specified in \cref{alg:cascade}. 
It splits the sample $S$ into a \emph{reference block} $S_0$ and a chain of $h=\max\{2,\lceil\log_4\min(k,n)\rceil+1\}$ \emph{data blocks} $S_1,\dots,S_h$, each containing $b = \lfloor n/(h+1)\rfloor$ data points. Since $n\ge3$, we have $h+1\le\max\{3,\lceil\log_4n\rceil+2\}\le n$, so $b\ge1$. We write $\hR_i(u)=\risk_{S_i}(u)$ for the empirical risk on $S_i$. If $(h+1)\lambda\ge\frac12$, our bound exceeds $\frac12$, which the algorithm achieves by answering $\frac12$ throughout (line~\ref{line:alg-trivial}). The remaining case, $(h+1)\lambda<\frac12$, is the \emph{non-trivial case}. 

\begin{algorithm}[t]
\caption{The cascade}\label{alg:cascade}
\begin{algorithmic}[1]
\Require sample $S\in Z^n$ with $n\ge3$, number of rounds $k$, failure probability $\beta$
\State $h\gets\max\{2,\lceil\log_4\min(k,n)\rceil+1\}$;\ \ $b\gets\lfloor n/(h+1)\rfloor$;\ \ $\lambda\gets21\sqrt{\log(60knh/\beta)/b}$
\If{$(h+1)\lambda\ge\frac12$}\label{line:alg-trivial} answer $\frac12$ in every round and stop \EndIf
\State split the first $(h+1)b$ points of $S$ into blocks $S_0,S_1,\dots,S_h$ of $b$ points each
\State $\score_0\gets1$;\ \ $\cL_i\gets\emptyset$ for $1\le i\le h-1$
\For{$t=1,2,\dots,k$}
  \State receive $u_t$;\ \ $i\gets h-1$
  \While{$i>0$} \Comment{check the levels, top first}
    \State $r_i\gets\hR_{i+1}(u_t)-\hR_i(u_t)-\pred_i(u_t)$\label{line:alg-residual} \Comment{$\pred_i$ from \eqref{eq:prediction} for current $\cL_i$}
    \If{$|r_i|>\lambda$}\label{line:alg-check} \Comment{the chain breaks at level $i$: a correction}
      \State $s\gets\operatorname{sign}(r_i)$;\ \ append $(u_t,s)$ to $\cL_i$;\ \ \textbf{break}\label{line:alg-correct}
    \EndIf
    \State $i\gets i-1$
  \EndWhile
  \State\label{line:alg-candidate} $\tR\gets\frac\lambda8\Bigl\lfloor\frac8\lambda\,\clip_{[0,1]}\bigl(\hR_{i+1}(u_t)+\sum_{j>i}\pred_j(u_t)\bigr)\Bigr\rfloor$
  \State\label{line:alg-publish} \algorithmicif\ $\tR\le\score_{t-1}-\lambda$ \algorithmicthen\ $\score_t\gets\tR$ \algorithmicelse\ $\score_t\gets\score_{t-1}$ \Comment{publishing step}
  \State output $\score_t$
\EndFor
\end{algorithmic}
\end{algorithm}

\paragraph{Checks and corrections.} 
Level $i$ keeps a list $\cL_i$ of pairs $(u,s)$ with $s\in\{-1,+1\}$, initially empty, from which it predicts the disagreement $\hR_{i+1}(u)-\hR_i(u)$ by \eqref{eq:prediction} below. 
For each submission $u$, the chain goes through the levels $i=h-1,h-2,\dots,1$. At level $i$, the cascade checks whether the disagreement between the empirical risks $\hR_{i}(u)$ and $\hR_{i+1}(u)$ is as predicted. The check passes if the absolute value of the \emph{residual} $r_i(u)=\hR_{i+1}(u)-\hR_i(u)-\pred_i(u)$ is below $\lambda = O(\sqrt{\log(kn/\beta)/b})$ (lines~\ref{line:alg-residual}--\ref{line:alg-check}). Otherwise, the chain \emph{breaks} at level $i$: a \emph{correction} is made by adding $(u,s)$ to $\cL_i$, where $s$ is the sign of the residual $r_i$ (line~\ref{line:alg-correct}), and the algorithm returns an estimate based on $\hR_{i+1}(u)$. 

\paragraph{Kernel and predictions.} To predict disagreements, we use the kernel $K$ and the prediction $\pred_i$ at level $i$,
\begin{equation}\label{eq:prediction}
K(u,u')=\frac1b\sum_{z\in S_0}u(z)\,u'(z),\qquad \pred_i(u)=\frac\lambda2\sum_{(u',s)\in\cL_i}s\,K(u,u').
\end{equation}
The kernel measures the similarity of two models on the reference block $S_0$, which is kept out of the chain so that the kernel does not depend on the blocks it compares. 
A correction at $u$ is a kernel-perceptron update. It moves the prediction for every model toward the observed disagreement, in proportion to the model's similarity to $u$. Since the kernel $K(u,u')$ takes values in $[0,1]$, no correction moves any prediction by more than $\lambda/2$.

\paragraph{Candidates and Rounding.} 
Let $i$ be the level whose check failed, setting $i=0$ if all checks passed. Then, the candidate score is built from $\hR_{i+1}$ plus all predictions at higher levels (line~\ref{line:alg-candidate}):
\begin{equation}\label{eq:rounding}
\tR=Q\bigl(\hR_{i+1}(u)+\sum_{j >  i}\pred_j(u)\bigr),\qquad\text{where}\qquad Q(x)=\frac\lambda8\Bigl\lfloor\frac{8\,\clip_{[0,1]}(x)}\lambda\Bigr\rfloor.
\end{equation}
The clipping and rounding by $Q$ to the 
grid $\grid=\{j\lambda/8:0\le j\le\lfloor8/\lambda\rfloor\}$ ensures that candidates only take on finitely many values, which is important for the proof's counting argument.

\paragraph{Publishing.} As in the Ladder, the score $\score_t$ is only updated when a candidate $\tR$ improves upon the previous score $\score_{t-1}$ by at least $\lambda$ (line~\ref{line:alg-publish}).

\section{Proof of the main theorem}\label{sec:mainproof}

The proof has two parts. The first is deterministic. If the top block $S_h$ estimates the risk of every submitted model to within $\lambda$, the passed checks transfer this accuracy down the cascade. Every published score is then within $(h+1)\lambda$ of the best risk submitted so far (\cref{sec:certify}). The second part shows that $S_h$ is accurate with high probability. This is difficult because the submitted models depend on all blocks through the published scores. To control this dependence, we cap the number of corrections at each level (\cref{sec:thresholds}). Under the caps, every run follows one of few possible transcripts, which record corrections and score changes, so the submitted models come from a small family that does not depend on $S_h$. A union bound over this family shows that $S_h$ is accurate on every submitted model. Finally, we show that with high probability no cap is reached, so the capped and original cascades agree for all $k$ rounds (\cref{sec:mistake,sec:counting}).

\subsection{Passed checks certify accuracy}\label{sec:certify}

A passed check says that, after correction by $\pred_i$, the risks $\hR_i$ and $\hR_{i+1}$
agree on the checked model up to $\lambda$. Chaining passed checks from any block up to $S_h$ transfers the accuracy of $S_h$ to the candidate.

\begin{lemma}[Passed checks certify accuracy]\label{lem:accuracy}
Consider a run of \cref{alg:cascade} in the non-trivial case in which $|\hR_h(u_t)-\risk_D(u_t)|\le\lambda$ for every $t$. Then, the candidate $\tR_t$ and the published score $\score_t$ satisfy
\begin{gather}
\risk_D(u_t)-(h+\tfrac18)\lambda\ \le\ \tR_t\ \le\ \risk_D(u_t)+h\lambda,\label{eq:candidate}\\
\min_{j\le t}\risk_D(u_j)-(h+\tfrac18)\lambda\ \le\ \score_t\ \le\ \min_{j\le t}\risk_D(u_j)+(h+1)\lambda,\label{eq:scores}
\end{gather}
for every $t$. In particular, the leaderboard error is at most $(h+1)\lambda$.
\end{lemma}

\begin{proof}
Fix $t$ and write $u=u_t$. As in the algorithm, let $i$ be the level whose check failed in round $t$, with $i=0$ if all checks passed. Every level $j$ with $i<j\le h-1$ passed its check, so $|\hR_{j+1}(u)-\hR_j(u)-\pred_j(u)|\le\lambda$. Summing these $h-1-i$ bounds, the empirical risks telescope, and
\[
\Bigl|\hR_{i+1}(u)+\sum_{j>i}\pred_j(u)-\hR_h(u)\Bigr|\ \le\ (h-1-i)\lambda\ \le\ (h-1)\lambda.
\]
Since $S_h$ is accurate on $u$, the argument of $Q$ is within $h\lambda$ of $\risk_D(u)$. Clipping to $[0,1]$ does not increase the distance to $\risk_D(u)\in[0,1]$, and rounding lowers a value by less than $\lambda/8$, proving \eqref{eq:candidate}.

Taking minima in \eqref{eq:candidate}, the bounds \eqref{eq:scores} follow from
\[
\min_{j\le t}\tR_j\ \le\ \score_t\ \le\ \min_{j\le t}\tR_j+\lambda\qquad(t\ge1).
\]
For the left inequality, $\score_t$ is the initial score $1$ or a candidate $\tR_j$ with $j\le t$, and candidates lie in $[0,1]$. For the right one, let $j\le t$ be a round with the smallest candidate. Whether or not $\tR_j$ is published, the publishing rule gives $\score_j\le\tR_j+\lambda$, and scores never increase, such that $\score_t \leq \score_j$.
\end{proof}

\subsection{The capped cascade}\label{sec:thresholds}
Given  \Cref{lem:accuracy}, only one probabilistic statement needs to be shown: $S_h$ is accurate on every submitted model. We prove this by analyzing a capped version of the cascade. In the non-trivial case, define the update budgets
\[
\capn_0=\min\{k,\lfloor1/\lambda\rfloor\},\qquad
\capn_i=\lceil\capn_0/4^i\rceil\quad(1\le i\le h-1).
\]
The \emph{capped cascade} follows \cref{alg:cascade} until a level $i\ge1$ makes its $\capn_i$-th correction. It completes that round, and then \emph{freezes}: in every remaining round it repeats its current score. \Cref{alg:capped} in \Cref{app:decoder} gives the pseudocode.  $C_0$ acts as the cap for publishing (i.e. level $0$): A score change moves the published score by at least $\lambda$ and this can happen at most $C_0$ times.
For a fixed sample and analyst's coins, the original and capped cascade agree until a cap is reached. The next two propositions show that, with high probability, the capped cascade is accurate and no cap is reached.

\subsection{Two high-probability events}\label{sec:events}

\begin{proposition}[No cap is reached]\label{prop:nocap}
In the non-trivial case, for every distribution $D$ and analyst, the capped and original cascade coincide for all $k$ rounds with probability at least $1-2\beta/3$.
\end{proposition}

\begin{proposition}[The top block is accurate for the capped cascade]\label{prop:lastblock}
In the non-trivial case, for every distribution $D$ and every analyst, every model $u_t$ submitted to the capped cascade satisfies $|\hR_h(u_t)-\risk_D(u_t)|\le\lambda$, for $1\le t\le k$, with probability at least $1-\beta/3$.
\end{proposition}

Both propositions are proved in \cref{sec:proof}. Together with \cref{lem:accuracy} they give the following guarantee, from which the main theorem follows.

\begin{proposition}[Guarantee in the non-trivial case]\label{prop:internal}
In the non-trivial case, for every distribution $D$ and every analyst, with probability at least $1-\beta$, every model $u_t$ submitted to the original cascade satisfies $|\hR_h(u_t)-\risk_D(u_t)|\le\lambda$, for $1\le t\le k$; hence every candidate satisfies \eqref{eq:candidate} and every score satisfies \eqref{eq:scores}. In particular, the leaderboard error is at most $(h+1)\lambda$.
\end{proposition}

\begin{proof}
Couple the capped and original cascades using the same sample and analyst's coins. By \cref{prop:nocap,prop:lastblock} and a union bound, with probability at least $1-2\beta/3-\beta/3=1-\beta$, the two interactions agree and $S_h$ is accurate on all $k$ models submitted to the capped cascade. Since the submitted models agree, $S_h$ is accurate on all submissions to the original cascade, and \cref{lem:accuracy} gives the candidate and score bounds.
\end{proof}

\begin{proof}[Proof of \cref{thm:main}]
Let $B=(\log m)^{3/2}\sqrt{\log(2kn/\beta)/n}$. The theorem states that, with probability at least $1-\beta$, the leaderboard error is at most $CB$ for a universal constant $C$. \Cref{app:constant} shows that $C=535$ suffices. The error is at most $(h+1)\lambda$ with probability at least $1-\beta$: in the non-trivial case by \cref{prop:internal}, and otherwise every score is $\frac12$, so the error is at most $\frac12\le(h+1)\lambda$. Now recall that $\lambda=21\sqrt{\log(60knh/\beta)/b}$, and that $b=\lfloor n/(h+1)\rfloor\ge n/(2(h+1))$. Hence
\begin{equation}\label{eq:rate}
(h+1)\lambda\ \le\ 21\sqrt2\,(h+1)^{3/2}\sqrt{\log(60knh/\beta)/n}\ =\ O(B),
\end{equation}
because $h+1=\max\{3,\lceil\log_4\min(k,n)\rceil+2\}=O(\log m)$ and $\log(60knh/\beta)=O(\log(2kn/\beta))$.
\end{proof}

\subsection{Roadmap}\label{sec:overview}

The rest of the proof establishes \cref{prop:nocap,prop:lastblock}. \Cref{sec:mistake} bounds the number of corrections. If level $i$ has corrected itself at $C_i$ models, a quadratic statistic of these models and the pair $(S_i,S_{i+1})$ is large (\cref{lem:mistake}). For typical reference blocks $S_0$ (\cref{lem:reference}), this is unlikely if the models are fixed before the pair is drawn (\cref{lem:energy}).

\Cref{sec:counting} handles adaptivity. It shows that when all blocks but a \emph{hidden} set $\cA$ are fixed, only a controlled number of algorithm transcripts are possible, no matter what is sampled inside $\cA$ (\cref{lem:replay}). This then allows us to apply union bounds to prove the propositions. First, 
a union bound over all transcripts the capped cascade could possibly produce shows that $S_0$ remains typical despite adaptivity. Then, we separately hide each pair $(S_i,S_{i+1})$ and apply  \cref{lem:energy} to prove \cref{prop:nocap}. Lastly, we hide $\{S_h\}$ and apply Hoeffding's inequality to prove \cref{prop:lastblock}. 

\section{Corrections are rare: the mistake bound}\label{sec:mistake}

This section shows that if level $i$ corrects itself at $c$ models, a statistic of these models and the blocks $S_i,S_{i+1}$, their \emph{energy}, exceeds $c\lambda^2/4$. Since the energy of a fixed list of models is unlikely to be large, corrections are rare for models fixed in advance. For a given level $i$ and a nonempty list $U=(u^{(1)},\dots,u^{(c)})$ of models, write $u(z)=\bigl(u^{(1)}(z),\dots,u^{(c)}(z)\bigr)\in[0,1]^c$ and
\[
\Sigma_U=I+\E_{z\sim D}\bigl[u(z)u(z)^\top\bigr],\qquad \gram_U=I+\frac1b\sum_{z\in S_0}u(z)u(z)^\top,\qquad \Delta_U=\hR_{i+1}(u)-\hR_i(u)\in\R^c ,
\]
where $\hR_i(u)$ is taken coordinatewise. By \eqref{eq:prediction}, $\gram_U$ is the Gram matrix of the list under the kernel $K$, plus the identity, so $\gram_U\succeq I$; and $\Sigma_U$ is its population counterpart. The \emph{energy} of $U$ at level $i$ is
\[
\cE_i(U)=\tfrac12\,\Delta_U^\top \gram_U^{-1}\Delta_U .
\]
It depends on the reference block through $\gram_U$ and on the pair $(S_i,S_{i+1})$ through $\Delta_U$.

\begin{lemma}[Mistake bound]\label{lem:mistake}
Fix a run of the (uncapped) cascade and a level $i$, and suppose that the first $c\ge1$ corrections at level $i$ occurred at the models $U=(u^{(1)},\dots,u^{(c)})$, in this order. Then
\begin{equation}\label{eq:mistake}
\cE_i(U)\ >\ c\lambda^2/4 .
\end{equation}
\end{lemma}

\begin{proof}
For $1\le\ell\le c$, let $s_\ell\in\{-1,+1\}$ be the sign of the residual $r_i(u^{(\ell)})$ at the $\ell$-th correction, which is the sign stored with $u^{(\ell)}$ in $\cL_i$. After these corrections, $\pred_i=\frac\lambda2\sum_\ell s_\ell K(\cdot,u^{(\ell)})$ by \eqref{eq:prediction}. For $0\le j\le c$, let $s^{(j)}\in\R^c$ have entries $s_1,\dots,s_j$ followed by zeros. 
We follow these vectors through the \emph{potential}
\[
\Phi(x)=\tfrac\lambda2\,x^\top\Delta_U-\tfrac{\lambda^2}8\,x^\top\gram_Ux\qquad(x\in\R^c).
\]
Since $\gram_U\succeq I$, the potential is strictly concave, and its maximum over $\R^c$, attained at $x=\frac2\lambda\gram_U^{-1}\Delta_U$, is the energy $\cE_i(U)$.

The $j$-th correction sets entry $j$ to the sign $s_j$ of the residual, and so moves the prediction from $s^{(j-1)}$ to $s^{(j)}$. The entries of $\gram_U$ are $(\gram_U)_{\ell j}=K(u^{(\ell)},u^{(j)})+\mathbf 1[\ell=j]$. At the $j$-th correction, the list $\cL_i$ contains exactly the earlier corrections, so $\pred_i(u^{(j)})=\frac\lambda2\sum_{\ell<j}s_\ell(\gram_U)_{\ell j}$ and $r_i(u^{(j)})=(\Delta_U)_j-\frac\lambda2\sum_{\ell<j}s_\ell(\gram_U)_{\ell j}$ for the residual $r_i(u^{(j)})$. Expanding $\Phi$, and using that $s^{(j)}$ and $s^{(j-1)}$ differ only in entry $j$ and $s_j^2=1$, the resulting change of $\Phi$ is
\[
\begin{aligned}
	\Phi(s^{(j)})-\Phi(s^{(j-1)})
	&=\tfrac\lambda2 s_j(\Delta_U)_j
	-\tfrac{\lambda^2}8\Bigl(
	\sum_{p,q\leq j}s_p s_q(\gram_U)_{pq}
	-\sum_{p,q<j}s_p s_q(\gram_U)_{pq}\Bigr)\\
	&=\tfrac\lambda2 s_j\Bigl((\Delta_U)_j
	-\tfrac\lambda2\sum_{\ell<j}s_\ell(\gram_U)_{\ell j}\Bigr)
	-\tfrac{\lambda^2}8(\gram_U)_{jj}=\tfrac\lambda2 s_j r_i(u^{(j)})
	-\tfrac{\lambda^2}8(\gram_U)_{jj}.
\end{aligned}
\]
The first term exceeds $\lambda^2/2$, since $s_j$ is the sign of the residual, and the residual $r_i(u^{(j)})$ exceeds $\lambda$ in absolute value when a correction is triggered. The second term is at most $\lambda^2/4$, since $(\gram_U)_{jj}=K(u^{(j)},u^{(j)})+1\le2$ because losses lie in $[0,1]$. So each correction raises $\Phi$ by more than $\lambda^2/4$. Starting from $\Phi(s^{(0)})=\Phi(0)=0$ and summing over the $c$ corrections gives $\cE_i(U)\ge\Phi(s^{(c)})>c\lambda^2/4$.
\end{proof}

The mistake bound is useful because the energy of a list $U$ that is fixed before the pair $(S_i,S_{i+1})$ is drawn is unlikely to be large. Two concentration lemmas make this precise. The first, based on a matrix Chernoff bound, shows that the reference block does not underestimate any combination of the losses in $U$ by more than a factor $2$, in the sense that $\gram_U\succeq\frac12\Sigma_U$. Under this condition, the energy is at most the squared norm of an average of $b$ independent centred vectors with covariance bounded by $2I$, and the second lemma bounds it by Bernstein's inequality and a net argument. Both lemmata are proven in \cref{app:concentration}.

\begin{lemma}[The reference block is representative]\label{lem:reference}
For a fixed nonempty list $U$ of length $c$, $\P_{S_0}\bigl[\gram_U\not\succeq\frac12\Sigma_U\bigr]\le c\,e^{-b/(7(c+1))}$.
\end{lemma}

\begin{lemma}[Fixed-list energy is bounded]\label{lem:energy}
Let $U$ be a fixed nonempty list of length $c\le1/(2\lambda)$, and fix $S_0$ such that $\gram_U\succeq\frac12\Sigma_U$. Then
\[
\P_{S_i,S_{i+1}}\bigl[\cE_i(U)\ \ge\ c\lambda^2/4\bigr]\ \le\ e^{-c\,(b\lambda^2/72-2)} .
\]
\end{lemma}
Fix a list $U$ of length $\capn_i$, and suppose that the first $\capn_i$ corrections at level $i$ occur at its models, in this order. Then $\cE_i(U)>\capn_i\lambda^2/4$ by \cref{lem:mistake}. By \cref{lem:reference}, $S_0$ is likely representative for $U$. Conditional on such an $S_0$, \cref{lem:energy} shows that this energy bound is unlikely over the pair $(S_i,S_{i+1})$. However, the realized corrections are not fixed in advance, since they depend on the blocks. \Cref{sec:counting} removes this dependence by a counting argument. 

\section{Adaptivity: the counting argument}\label{sec:counting}

The concentration bounds of \cref{sec:mistake} apply only to models that are fixed before the relevant blocks are drawn. The submitted models, however, depend on all blocks through the published scores. To apply these bounds for a given analyst, we hide some blocks, fixing all others, and show that all possible records of corrections and score changes (and thus all submitted models) belong to a small family that does not depend on the hidden blocks. Probability subscripts such as $\P_{S_h}$ name the hidden blocks; all other blocks are fixed.
We formalize this description-length argument~\cite{BH15} in one lemma and then prove \cref{prop:nocap,prop:lastblock}. Throughout, assume the non-trivial case and consider the $k$-round interaction with the capped cascade of \cref{sec:thresholds}.

\subsection{Conditional description length}\label{sec:possible}

View the capped cascade as $h$ processes: the levels $1,\dots,h-1$ and the publishing process (i.e. level $0$). A \emph{transcript} records, for each process, all its corrections (or score changes for level $0$) across the $k$ rounds: the round, sign and candidate score for a correction, and the round and new score for a score change. By construction, Process $P$ has at most $\capn_P$ entries.
Each process reads only a few blocks. Given the analyst's coins, the transcript's entries from earlier rounds determine the current model $u$ and the correction lists $\cL_i$. Given these, level $i$ only needs $S_0$, $S_i$ and $S_{i+1}$ to compute the prediction residual $r_i$, decide whether the chain breaks, and to compute its candidate.

 Hence, if some blocks are hidden, every process not reading them can be simulated round by round from the visible blocks and the transcript entries of all processes that read the hidden blocks.  Whether the run has frozen similarly only  depends on the correction counts, which are part of the transcript. The next lemma turns this into a bound on the number of possible transcripts when some blocks are hidden, and all other blocks are fixed:

\begin{lemma}[Conditional description length]\label{lem:replay}
For a set $\cA$ of hidden blocks, fix the analyst's coins and all samples outside $\cA$. Let $\cP_\cA$ be the set of processes that read at least one block in $\cA$. Then there is a finite family $\cT_\cA$ of transcripts, determined by the fixed samples, such that for $\Mgrid=|\grid|=\lfloor8/\lambda\rfloor+1$ and $\nu=\log(1+2k\Mgrid)$.
\begin{enumerate}[label=(\alph*),itemsep=0.1em,topsep=0.2em]
\item 
\[
|\cT_\cA|\le\exp\Bigl(\nu\sum_{P\in\cP_\cA}\capn_P\Bigr).
\]
\item For every value of the hidden blocks, the realized transcript of the capped cascade belongs to $\cT_\cA$. Each $\tau\in\cT_\cA$ determines all $k$ scores and submitted models $u_1(\tau),\dots,u_k(\tau)$, as well as the  ordered list $U_i(\tau)$ of corrected models at each level $i$.
\item Let $\cT_\all$ be the family of all transcripts in which each process $P$ has at most $\capn_P$ entries, no two in the same round, with all candidates and scores in $\grid$. Then $\cT_\cA\subseteq\cT_\all$ and $|\cT_\all|\le\exp\bigl(\nu\sum_{P=0}^{h-1}\capn_P\bigr)$. 
\end{enumerate}
\end{lemma}

\begin{proof}[Proof idea]
To replay a run from the blocks outside $\cA$, only the entries of processes in $\cP_\cA$ need to be specified, and each entry takes one of at most $2k\Mgrid$ values. 
At most $\capn_P$ transcript entries, padded with a blank symbol, have at most $(1+2k\Mgrid)^{\capn_P}$ encodings for process $P$. 
For (c), every transcript in $\cT_\cA$ has the properties defining $\cT_\all$, and the same encoding bounds $|\cT_\all|$. \Cref{app:replay} gives the construction and verifies these claims in detail.
\end{proof}
The proofs of \cref{prop:nocap,prop:lastblock} in \cref{sec:proof} apply \cref{lem:replay} to small sets of hidden blocks. Each block other than $S_0$ is read by at most two processes, so the resulting families are small. If $\cA=\{S_i,S_{i+1}\}$ with $1\le i\le h-1$, the processes reading $\cA$ are at most  $i-1$, $i$ and $i+1$.
As we show in \cref{lem:basic}, their budgets satisfy $\capn_{i-1}\le4\capn_i$ and $\capn_{i+1}\le\capn_i$, so they sum to at most $6\capn_i$. If $\cA=\{S_h\}$, the only process reading $\cA$ is level $h-1$, whose budget is $\capn_{h-1}=1$. Thus
\begin{equation}\label{eq:local-families}
\begin{aligned}
\cA=\{S_i,S_{i+1}\}&\quad\Longrightarrow\quad |\cT_\cA|\le e^{6\capn_i\nu},\\
\cA=\{S_h\}&\quad\Longrightarrow\quad |\cT_\cA|\le e^\nu.
\end{aligned}
\end{equation}

\subsection{The reference block and the two union bounds}\label{sec:proof}

We now prove \cref{prop:nocap,prop:lastblock}, each by a union bound over families in \eqref{eq:local-families}. For \cref{prop:nocap}, we hide each adjacent pair $S_i,S_{i+1}$ in turn, apply \cref{lem:energy} to every list of corrected models arising from $\cT_\cA$, and take a union bound over the levels. For \cref{prop:lastblock}, we hide $S_h$ and apply Hoeffding's inequality to every submitted model arising from $\cT_\cA$. 

The first application has one prerequisite: \cref{lem:energy} requires $\gram_U\succeq\frac12\Sigma_U$ for each list of corrected models $U$. This condition is a property of $S_0$, which $\cT_\cA$ depends on. We therefore first show that, with probability at least $1-\beta/3$, $S_0$ satisfies this condition simultaneously for all lists of corrected models $U_i(\tau)$ with $\tau\in\cT_\all$ and $1\le i\le h-1$.

\begin{proof}[Proof of \cref{prop:nocap}]
Fix the analyst's coins; all bounds hold for every choice of coins.

\emph{First make $S_0$ typical.} Let $E_{\mathrm{ref}}$ be the event that $\gram_U\succeq\frac12\Sigma_U$ for every nonempty list $U=U_i(\tau)$ with transcript $\tau\in\cT_\all$ at all levels $1\le i\le h-1$. Since $\cT_\all$ is a fixed family and each list $U_i(\tau)$ is determined by $\tau$ and the coins, this event depends only on $S_0$ and the fixed coins. Unlike $\cT_\cA$, the family $\cT_\all$ does not depend on $S_0$, so these lists are fixed before $S_0$ is drawn. By \cref{lem:replay}(c),
\begin{equation}\label{eq:possible-lists}
|\cT_\all|\le e^{(2\capn_0+h)\nu},
\end{equation}
since $\sum_{P=0}^{h-1}\capn_P=\capn_0+\sum_{j=1}^{h-1}\lceil\capn_0/4^j\rceil\le2\capn_0+h$. Each such list has length $c\le\capn_1$, as the caps $C_i$ decrease in $i$. 
Since $c\,e^{-b/(7(c+1))}$ increases with $c$, \cref{lem:reference} bounds the probability that a single list violates the condition by $\capn_1e^{-b/(7(\capn_1+1))}$. A union bound over the at most $(h-1)|\cT_\all|$ lists gives
\[
\P_{S_0}[E_{\mathrm{ref}}^c]\le (h-1)\,|\cT_\all|\,\capn_1 e^{-b/(7(\capn_1+1))}\le (h-1)\,\capn_1\,e^{(2\capn_0+h)\nu-b/(7(\capn_1+1))},
\]
where the second step uses \eqref{eq:possible-lists}.
Since $\capn_0$, $\capn_1$ and $h$ are $O(1/\lambda)$, the exponent is $O(\nu/\lambda)-\Omega(b\lambda)$. As $b\lambda^2$ is a large multiple of $\nu$, the negative part dominates; \cref{lem:refcount} bounds the probability by $\beta/3$.

\emph{Then hide an adjacent pair.} Let $N_i(t)$ count the capped cascade's corrections at level $i$ through round $t$, so $N_i(k)\le\capn_i$. For each level $i$, let $F_i=\{N_i(k)=\capn_i\}$ be the event that level $i$ reaches its cap. Put $\cA=\{S_i,S_{i+1}\}$, and fix every block outside $\cA$ at values for which $E_{\mathrm{ref}}$ holds; this is possible because $E_{\mathrm{ref}}$ depends only on $S_0$ and the fixed coins. Since the blocks are independent, this does not affect the distribution of $S_i$ and $S_{i+1}$, while $\cT_\cA$ is fixed and has at most $e^{6\capn_i\nu}$ transcripts. On $F_i$, the realized transcript belongs to this family and its level-$i$ list of corrected models has length $\capn_i$. All these corrections occur before or in the round that causes freezing, when the capped run still agrees with the original cascade. Thus, for this list $U$, \cref{lem:mistake} gives energy $\cE_i(U)>\capn_i\lambda^2/4$. Every list $U=U_i(\tau)$ with $\tau\in\cT_\cA$ is fixed without the hidden pair. Since $\cT_\cA\subseteq\cT_\all$ by \cref{lem:replay}(c), $E_{\mathrm{ref}}$ gives $\gram_U\succeq\frac12\Sigma_U$. Since $\capn_i\le\capn_1\le1/(2\lambda)$ by \cref{lem:basic}, \cref{lem:energy} applies to every such list of length $\capn_i$. A union bound over these lists gives
\[
\P_{S_i,S_{i+1}}[F_i]\le e^{6\capn_i\nu}\,e^{-\capn_i(b\lambda^2/72-2)}.
\]
Each of the $\capn_i$ corrections multiplies the number of lists by at most $e^{6\nu}$, but the probability of each list by $e^{-(b\lambda^2/72-2)}$. As $b\lambda^2/72$ exceeds $6\nu+2$, the latter factor dominates; \cref{lem:paircount} shows that the right-hand side is at most $\beta/(3h)$.
Averaging this bound over all fixed values for which $E_{\mathrm{ref}}$ holds gives $\P[E_{\mathrm{ref}}\cap F_i]\le{\P[F_i\mid E_{\mathrm{ref}}]\le}\beta/(3h)$. A cap is reached exactly on $\bigcup_{i=1}^{h-1}F_i$, so
\[
\P[\text{some cap is reached}]\le\P[E_{\mathrm{ref}}^c]+\sum_{i=1}^{h-1}\P[E_{\mathrm{ref}}\cap F_i]\le\frac\beta3+\frac{(h-1)\beta}{3h}\le\frac{2\beta}3.
\]
But when no cap is reached, the capped cascade executes every round exactly as the original cascade. This proves the proposition.
\end{proof}

\begin{proof}[Proof of \cref{prop:lastblock}]
Fix the analyst's coins and every block except $S_h$. By \cref{lem:replay} and \eqref{eq:local-families}, the realized transcript of the capped cascade belongs to a fixed family $\cT_{\{S_h\}}$ of at most $e^\nu$ transcripts $\tau$, each specifying $k$ submitted models $u_1(\tau),\dots,u_k(\tau)$ without seeing $S_h$. For a model $u$ fixed without seeing $S_h$, the values $u(z)$ for $z\in S_h$ are independent random variables in $[0,1]$ with mean $\risk_D(u)$. Applying Hoeffding's inequality (\cref{lem:hoeffding}) with $t=b\lambda$ to these values and their negatives gives $\P_{S_h}[|\hR_h(u)-\risk_D(u)|>\lambda]\le2e^{-2b\lambda^2}$. A union bound over these at most $ke^\nu$ models $u_t(\tau)$, which include every submitted model $u_t$, gives
\[
\P_{S_h}\bigl[\exists t\le k:\ |\hR_h(u_t)-\risk_D(u_t)|>\lambda\bigr]\le2k\,e^{\nu-2b\lambda^2}\le\beta/3,
\]
since $2b\lambda^2=882\log(60knh/\beta)$, and $\nu\le\log(60knh/\beta)$ by \cref{lem:grid}, we have $\nu-2b\lambda^2\le-881\log(60knh/\beta)\le\log(\beta/6k)$. Averaging over the fixed blocks and coins proves the proposition.
\end{proof}

\section{Adaptive statistical queries}\label{sec:ada}
\paragraph{Setting} In adaptive data analysis, an algorithm holding $S\sim D^n$ produces answers $a_1,a_2,\dots$ to statistical queries $q_1,q_2,\dots\colon Z\to[0,1]$, where $q_\ell$ may depend on the earlier answers and on the coins of an analyst, who knows $D$. For $\alpha,\beta\in(0,1]$, the algorithm is \emph{$(\alpha,\beta)$-accurate on $k'$ queries} if for every $D$ and every analyst, with probability at least $1-\beta$, $\max_{1\le \ell\le k'}|a_\ell-\E_Dq_\ell|\le\alpha$; it is \emph{also accurate on the sample} if, on the same event, $\max_{1\le \ell\le k'}|a_\ell-\risk_S(q_\ell)|\le\alpha$, where $\risk_S(q_\ell)=\frac1n\sum_{z\in S}q_\ell(z)$ is the empirical mean.

\paragraph{The Reduction}  A natural approach is to submit each query $q_\ell$ to the cascade as a model and answer with its candidate score $\tR$, which is accurate by \cref{prop:internal}. But releasing every candidate would invalidate the counting of \cref{sec:counting}, which concerns an analyst who sees only the published scores. We instead use a variant of the shifted-model reduction of Hardt~\cite[Section~3]{Har17}, which acts as an analyst for the cascade and needs only its leaderboard guarantee: if $\varepsilon$ bounds the leaderboard error, every published score is within $\varepsilon$ of the smallest risk submitted so far. To answer $q$ at current score $c$, the reduction submits the \emph{shifted models} $u_i=c-i\varepsilon+q/4$, with risk $c-i\varepsilon+\E_Dq/4$, for $i=1,2,\dots$, until the score falls below $c-2\varepsilon$. The new score is then within $\varepsilon$ of the risk of $u_i$, which determines $\E_Dq$ up to $4\varepsilon$. 
Each query lowers the score by only $O(\varepsilon)$, so $\Omega(1/\varepsilon)$ queries fit before the shifts become negative. Choosing $\varepsilon$ of the order of the leaderboard error bound in \cref{thm:main} gives the following corollary, proven in \cref{app:ada}.

\begin{corollary}[Adaptive statistical queries]\label{cor:ada}
Let $n\ge3$. For failure probability $\beta$, and the error level
\[
\alpha=C'(\log n)^{3/2}\sqrt{\log(n/\beta)/n},\qquad C'=3.2\cdot10^4 .
\]
There is a deterministic algorithm holding $S\sim D^n$ that is $(\alpha,\beta)$-accurate on $\lfloor1/\alpha\rfloor$ queries. In particular, for constant $\beta$, it answers $\Omega(\sqrt n/\log^2n)$ adaptively chosen statistical queries with error $O(\log^2n/\sqrt n)$.
\end{corollary}

Cohen, Kaplan, Mansour, Sapir and Stemmer~\cite[Theorem~5.7]{CKMSS26} show that, on sufficiently large domains, deterministic mechanisms can be forced to fail after $\tilde O(n)$ adaptively chosen statistical queries, even at constant accuracy. \Cref{cor:ada} answers $\Omega(\sqrt n/\log^2n)$ queries, below this limit.

\paragraph{Separation from sample accuracy.} Take $\beta=1/100$, so that $k'=\lfloor1/\alpha\rfloor=\Theta(\sqrt n/\log^2n)$ and $\alpha=\Theta(\log^2n/\sqrt n)$ in \cref{cor:ada}. If the algorithm were also accurate on the sample,  with probability at least $99/100$, for all $\ell\le k'$, we would have
$
|\risk_S(q_\ell)-\E_Dq_\ell|\ \le\ |\risk_S(q_\ell)-a_\ell|+|a_\ell-\E_Dq_\ell|\ \le\ 2\alpha .
$
Nissim, Smith, Steinke, Stemmer and Ullman~\cite[Corollary~3.2]{NSSSU18} show that any algorithm for which both $|a_\ell-\E_Dq_\ell|\leq 2\alpha$  and $|\risk_S(q_\ell)-\E_Dq_\ell|\leq 2\alpha$ for all $\ell\le k'$, with failure probability $\beta\le1/100$, needs $n=\Omega(\sqrt{k'}/(\alpha^2\sqrt{\log(1/\alpha)}))$ samples, provided that $\alpha=\tilde\Omega(1/\sqrt n)$ (\cref{app:lower}). With our values $\alpha=\Theta(\log^2n/\sqrt n)$ and $k'=\Theta(\sqrt n/\log^2n)$, the bound becomes
$
n\ =\ \Omega\Bigl({n^{5/4}}/{\log^{11/2}n}\Bigr) .
$
This is clearly not possible. So for large $n$, there is a regime in which accuracy on both the sample and the population is not achievable, while \cref{cor:ada} shows that accuracy on the population is.

For population accuracy alone, $\Omega(\sqrt{k'}/\alpha)$ samples are necessary~\cite{SU15,LT24}. Lyu and Talwar~\cite{LT24} describe closing the gap to $\Omega(\sqrt{k'}/\alpha^2)$ as an important open question and  prove an $\Omega(1/\alpha^2)$ lower bound for $k' = \Omega(1/\alpha^2)$ queries (\cref{app:lower}).  \Cref{cor:ada} answers the question in the negative for $k'=\Theta(1/\alpha)$. With $\beta=1/100$, squaring $\alpha=C'(\log n)^{3/2}\sqrt{\log(100n)/n}$ gives $n=O(\log^4(n)/\alpha^2)$, and $\log n=O(\log(1/\alpha))$. So the reduction can answer $k'=\lfloor1/\alpha\rfloor$ queries using $n=O(\log^4(1/\alpha)/\alpha^2)$ samples, asymptotically fewer than $\sqrt{k'}/\alpha^2=\Theta(\alpha^{-5/2})$. For $k'\gg1/\alpha$, the question remains open.

\section{AI Methodology}
\begin{flushleft}
\renewcommand{\arraystretch}{1.3}
\begin{tabular}{@{}l@{\qquad}c@{}}
\textbf{Activity} & \textbf{AI used} \\
Asking the research question & No \\
Coming up with the approach & Yes \\
Proof development & Yes \\
Writing and exposition & Yes \\
Checking for bugs & Yes \\
Other supporting tasks & Yes \\
\end{tabular}
\end{flushleft}

\paragraph{Details (elaborating on the points above).}
The algorithm and proof were developed by GPT6 Astra agents in a custom harness prompted to improve upon the Shaky Ladder algorithm's rate. After an initial stochastic version of the algorithm was developed, the authors identified sample splitting and the learned corrections as the key idea, and prompted the agents to simplify the algorithm, making it deterministic. The initial draft of the manuscript was written by Claude Agents, based on GPT Astra's notes. The authors then restructured the manuscript and made substantial edits to improve readability. The authors checked all proofs, step by step.

\clearpage
\appendix
\crefalias{section}{appendix}

\section{The capped cascade and replay decoder}\label{app:decoder}

This appendix specifies the capped cascade and proves \cref{lem:replay}. The replay analysis assumes the non-trivial case.

\subsection{The capped cascade}\label{app:capped}

\Cref{alg:capped} has the same inputs, parameter choices and initialization as \cref{alg:cascade}. Shaded lines add the budgets from \cref{sec:thresholds} and the freeze rule; all other steps are identical. The cap check precedes the checks of the current round, so a round that reaches a cap is completed normally, including its publishing step. From the next round onward, the score and correction lists stay fixed, while the analyst continues to submit models based on the scores it receives.

\begin{algorithm}[H]
\caption{The capped cascade}\label{alg:capped}
\begin{algorithmic}[1]
\Require sample $S\in Z^n$ with $n\ge3$, number of rounds $k$, failure probability $\beta$
\State $h\gets\max\{2,\lceil\log_4\min(k,n)\rceil+1\}$;\ \ $b\gets\lfloor n/(h+1)\rfloor$;\ \ $\lambda\gets21\sqrt{\log(60knh/\beta)/b}$
\If{$(h+1)\lambda\ge\frac12$} answer $\frac12$ in every round and stop \EndIf
\State split the first $(h+1)b$ points of $S$ into blocks $S_0,S_1,\dots,S_h$ of $b$ points each
\capadditiontrue
\State $\capn_0\gets\min\{k,\lfloor1/\lambda\rfloor\}$;\ \ $\capn_i\gets\lceil\capn_0/4^i\rceil$ for $1\le i\le h-1$
\capadditionfalse
\State $\score_0\gets1$;\ \ $\cL_i\gets\emptyset$ for $1\le i\le h-1$
\For{$t=1,2,\dots,k$}
  \State receive $u_t$;\ \ $i\gets h-1$
  \capadditiontrue
  \If{$|\cL_j|=\capn_j$ for some $1\le j\le h-1$}
    \State $\score_t\gets\score_{t-1}$;\ \ output $\score_t$;\ \ \textbf{continue}
  \EndIf
  \capadditionfalse
  \While{$i>0$} \Comment{check the levels, top first}
    \State $r_i\gets\hR_{i+1}(u_t)-\hR_i(u_t)-\pred_i(u_t)$ \Comment{$\pred_i$ from \eqref{eq:prediction} for current $\cL_i$}
    \If{$|r_i|>\lambda$} \Comment{the chain breaks at level $i$: a correction}
      \State $s\gets\operatorname{sign}(r_i)$;\ \ append $(u_t,s)$ to $\cL_i$;\ \ \textbf{break}
    \EndIf
    \State $i\gets i-1$
  \EndWhile
  \State $\tR\gets\frac\lambda8\Bigl\lfloor\frac8\lambda\,\clip_{[0,1]}\bigl(\hR_{i+1}(u_t)+\sum_{j>i}\pred_j(u_t)\bigr)\Bigr\rfloor$
  \State \algorithmicif\ $\tR\le\score_{t-1}-\lambda$ \algorithmicthen\ $\score_t\gets\tR$ \algorithmicelse\ $\score_t\gets\score_{t-1}$ \Comment{publishing step}
  \State output $\score_t$
\EndFor
\end{algorithmic}
\end{algorithm}

\begin{lemma}[Budgets]\label{lem:basic}
$\capn_{i-1}\le4\capn_i$ for $1\le i\le h-1$, and $1=\capn_{h-1}\le\capn_{h-2}\le\dots\le\capn_1\le1/(2\lambda)$.
\end{lemma}

\begin{proof}
In the non-trivial case, $h\ge2$ and $(h+1)\lambda<\frac12$ give $\lambda<1/6$.

First, the budgets $\capn_i=\lceil\capn_0/4^i\rceil$ do not increase with $i$. Second, $\capn_0\le4\lceil\capn_0/4\rceil=4\capn_1$, while $\lceil4x\rceil\le4\lceil x\rceil$ with $x=\capn_0/4^i$ gives $\capn_{i-1}\le4\capn_i$ for $2\le i\le h-1$. Third, $\capn_1\le\capn_0/4+1\le1/(4\lambda)+1\le1/(2\lambda)$ because $\lambda<\frac14$.

It remains to show that $\capn_{h-1}=\lceil\capn_0/4^{h-1}\rceil=1$, that is, $1\le\capn_0\le4^{h-1}$. The lower bound holds because $k\ge1$ and $1/\lambda>6$. For the upper bound, $\log(60knh/\beta)\ge\log120>4$ and $b\le n$ give $\lambda=21\sqrt{\log(60knh/\beta)/b}\ge42/\sqrt n\ge1/n$, so $\capn_0=\min\{k,\lfloor1/\lambda\rfloor\}\le\min\{k,n\}$. Finally, $h=\max\{2,\lceil\log_4\min\{k,n\}\rceil+1\}$ gives $h-1\ge\lceil\log_4\min\{k,n\}\rceil\ge\log_4\min\{k,n\}$, so $C_0\leq \min\{k,n\}\le4^{h-1}$.
\end{proof}

\subsection{The replay decoder}\label{app:replay}

Fix the analyst's coins. Formally, an entry of a level $i\ge1$ is a triple $(t,s,\tR)$: the round, sign and candidate of a correction. An entry of process $0$ is a pair $(t,\score_t)$, including score changes to a candidate supplied by a level whose check failed. A transcript is a tuple $\tau=(\tau_0,\dots,\tau_{h-1})$, where $\tau_P$ is the set of entries of process $P$ over all $k$ rounds. Given the analyst's coins, $\tau_0$ determines all $k$ scores and hence all submitted models, including those after freezing. The \emph{list of corrected models} $U_i(\tau)$ consists of the models $u_t$ with $(t,s,\tR)\in\tau_i$, in increasing order of $t$.
Fix a set $\cA$ of blocks. A \emph{schedule} for $\cA$ is a family $\sched=(\sched_P)_{P\in\cP_\cA}$, where $\sched_i$, for a level $i\ge1$, is a set of triples $(t,s,\tR)$ with $t\in\{1,\dots,k\}$, $s\in\{-1,+1\}$ and $\tR\in\grid$, and $\sched_0$, for the publishing process, is a set of pairs $(t,\tR)$ with $\tR\in\grid$. The schedule is \emph{admissible} if every $\sched_P$ has at most $\capn_P$ elements, no two of which share a round. In \cref{alg:decoder}, shaded lines differ from \cref{alg:capped}; all other steps are those of the capped cascade, without its outputs.

\begin{algorithm}[H]
\caption{The decoder $\Dec_\cA$}\label{alg:decoder}
\begin{algorithmic}[1]
\Require the analyst's coins, the blocks outside $\cA$,
\Statex \phantom{\algorithmicrequire\ }and an admissible schedule $\sched=(\sched_P)_{P\in\cP_\cA}$
\State $\score_0\gets1$;\ \ $\cL_i\gets\emptyset$ for $1\le i\le h-1$
\capadditiontrue
\State $\tau_P\gets\emptyset$ for $0\le P\le h-1$
\capadditionfalse
\For{$t=1,2,\dots,k$}
  \capadditiontrue
  \State $u_t\gets$ the analyst's choice given its coins and $\score_1,\dots,\score_{t-1}$
  \capadditionfalse
  \If{$|\cL_j|=\capn_j$ for some $1\le j\le h-1$}
    \State $\score_t\gets\score_{t-1}$;\ \ \textbf{continue} \Comment{frozen: ignore the schedule}
  \EndIf
  \capadditiontrue
  \State $i\gets h-1$;\ \ $\tR\gets\score_{t-1}$
  \capadditionfalse
  \While{$i>0$} \Comment{check the levels, top first}
    \capadditiontrue
    \If{$i\in\cP_\cA$}
      \If{$\sched_i$ contains an element $(t,s,\tR')$}
        \State $\tR\gets\tR'$;\ \ append $(u_t,s)$ to $\cL_i$;\ \ \textbf{break}
      \EndIf
    \Else \Comment{$S_0$, $S_i$ and $S_{i+1}$ are known}
    \capadditionfalse
      \State $r_i\gets\hR_{i+1}(u_t)-\hR_i(u_t)-\pred_i(u_t)$ \Comment{$\pred_i$ from \eqref{eq:prediction} for current $\cL_i$}\label{line:dec-residual}
      \If{$|r_i|>\lambda$} \Comment{the chain breaks at level $i$: a correction}
        \State $s\gets\operatorname{sign}(r_i)$;\ \ append $(u_t,s)$ to $\cL_i$;\ \ \textbf{break}\label{line:dec-fire}
      \EndIf
    \EndIf
    \State $i\gets i-1$
  \EndWhile
  \capadditiontrue
  \If{$i\notin\cP_\cA$} \Comment{$S_0$ and $S_{i+1}$ are known}
  \capadditionfalse
    \State $\tR\gets\frac\lambda8\Bigl\lfloor\frac8\lambda\,\clip_{[0,1]}\bigl(\hR_{i+1}(u_t)+\sum_{j>i}\pred_j(u_t)\bigr)\Bigr\rfloor$\label{line:dec-candidate}
  \capadditiontrue
  \ElsIf{$i=0$ and $\sched_0$ contains an element $(t,\tR')$}
    \State $\tR\gets\tR'$
  \EndIf
  \If{$i>0$} add $(t,s,\tR)$ to $\tau_i$ \EndIf
  \capadditionfalse
  \State \algorithmicif\ $\tR\le\score_{t-1}-\lambda$ \algorithmicthen\ $\score_t\gets\tR$ \algorithmicelse\ $\score_t\gets\score_{t-1}$ \Comment{publishing step}
  \capadditiontrue
  \If{$\score_t<\score_{t-1}$} add $(t,\score_t)$ to $\tau_0$ \EndIf
  \capadditionfalse
\EndFor
\capadditiontrue
\State \Return the \emph{decoded transcript} $\tau=(\tau_0,\tau_1,\dots,\tau_{h-1})$
\capadditionfalse
\end{algorithmic}
\end{algorithm}

Every process reads $S_0$, through the kernel in its predictions. If $S_0\in\cA$, then $\cP_\cA$ contains all processes, so lines~\ref{line:dec-residual}--\ref{line:dec-fire} and~\ref{line:dec-candidate} never run and the decoder reads every entry from the schedule. If $S_0\notin\cA$, every prediction $\pred_j$ can be evaluated, even for a hidden level $j$, because it depends only on $S_0$ and on $\cL_j$, which the decoder is supplied from the schedule.

The decoder uses the schedule as follows. After freezing, it ignores the schedule entirely. Before, a scheduled correction of level $i$ in round $t$ is used only if the checks at all higher levels passed in round $t$. A scheduled score change is used only if all checks passed in round $t$, and it changes the score only if the supplied value is at least $\lambda$ below the current one. If the chain does not break and the publishing process is hidden but has no scheduled entry in round $t$, its candidate defaults to $\tR=\score_{t-1}$, which leaves the score unchanged.

The decoded transcript records every correction and score change the decoder makes over all $k$ rounds, whether supplied by the schedule or computed from the visible blocks. A decoded transcript need not arise from any sample.

\begin{lemma}[The decoder]\label{lem:decoder}
Fix $\cA$ and the values of the blocks outside $\cA$.
\begin{enumerate}[label=(\alph*),itemsep=0.1em,topsep=0.2em]
\item \emph{Invariants.} In every decoded transcript, every recorded candidate and score lies in $\grid$; every element of $\tau_0$ lowers the score by at least $\lambda$; at most one level $i\ge1$ has an element in any given round; each $\tau_P$ has at most $\capn_P$ elements, no two in the same round; and no entry lies in a round after any correction count reaches its cap.
\item \emph{Reconstruction.} Fix also the blocks in $\cA$, and let $\tau^*$ be the transcript of the capped cascade on the resulting sample. Then $(\tau^*_P)_{P\in\cP_\cA}$ is an admissible schedule, and $\Dec_\cA$ outputs $\tau^*$ on it.
\item \emph{Counting.} There are at most $\exp\bigl(\nu\sum_{P\in\cP_\cA}\capn_P\bigr)$ admissible schedules.
\end{enumerate}
\end{lemma}

\begin{proof}
(a) Every recorded candidate is a supplied grid point or a value of $Q$, hence lies in $\grid$. By the publishing step, every recorded score is such a candidate and lies at least $\lambda$ below the previous score. The loop over levels stops once the chain breaks, so at most one level has an element in any given round. Each process records at most one entry per round, so no two elements of $\tau_P$ share a round. Since the score starts at $1$ and stays in $[0,1]$, it changes at most $\min\{k,\lfloor1/\lambda\rfloor\}=\capn_0$ times, so $\tau_0$ has at most $\capn_0$ elements. A round that starts with any correction count at its cap repeats the score and makes no corrections or score changes, so each $\tau_i$ has at most $\capn_i$ elements. Finally, the cap rule just used shows that no entry lies in a round after a correction count reaches its cap.

(b) The schedule is admissible: each process has at most one entry per round, recorded candidates and scores lie in $\grid$, and process $P$ has at most $\capn_P$ entries by construction of the capped cascade (\cref{sec:thresholds}). Suppose that $t\le k$ and the decoder agrees with the capped run through round $t-1$. The scores $\score_1,\dots,\score_{t-1}$ agree, hence so do $u_t$ and the lists. If a cap has been reached, both repeat the current score and make no corrections or score changes. Otherwise, both check the levels from the top. For a checked level $i\in\cP_\cA$, the chain breaks there in the decoder exactly when $\tau^*_i$ has an element in round $t$, that is, when its check failed in the run, with the recorded sign and candidate. A level $i\notin\cP_\cA$ reads only visible blocks, so the decoder repeats the run's check. Hence the chain breaks at the same level, or nowhere, with the same sign, and the lists agree.

For the candidate, a source outside $\cP_\cA$ (the level whose check failed, or the publishing process if all checks passed) is again computed as in the run, and a level in $\cP_\cA$ supplies its recorded candidate. If all checks passed and the publishing process is in $\cP_\cA$, the decoder uses $\score_t$ if $\tau^*_0$ has an element $(t,\score_t)$ and the default $\score_{t-1}$ otherwise; either way the publishing step reproduces $\score_t$, since score changes are by at least $\lambda$. Thus round $t$ agrees, including the recorded entries and whether a cap has been reached. Induction through all $k$ rounds proves the claim.

(c) An element of $\sched_i$ is a round, a sign and a grid point, and an element of $\sched_0$ is a round and a grid point, so each $\sched_P$ is a subset of a fixed set of at most $2k\Mgrid$ elements. Each such subset of size at most $\capn_P$ is the set of non-blank entries of a sequence of length $\capn_P$ over these elements and a blank symbol, so there are at most $(1+2k\Mgrid)^{\capn_P}=e^{\nu\capn_P}$ of them. The schedule is indexed by process, so the number of admissible schedules is at most the product of these bounds over $P\in\cP_\cA$.
\end{proof}

\begin{proof}[Proof of \cref{lem:replay}]
Let $\cT_\cA$ be the set of outputs of $\Dec_\cA$ on admissible schedules. It does not depend on the hidden blocks, since the decoder never reads them, and it has at most as many elements as there are admissible schedules, which proves (a) by \cref{lem:decoder}(c). 

For (b), fix any values of the hidden blocks, and let $\tau^*$ be the realized transcript of the capped cascade. By \cref{lem:decoder}(b), $\tau^*$ is the output of $\Dec_\cA$ on the admissible schedule $(\tau^*_P)_{P\in\cP_\cA}$, so $\tau^*\in\cT_\cA$. As noted at the start of \cref{app:replay}, every transcript $\tau$ determines all $k$ scores and submitted models, and hence the lists $U_i(\tau)$. This proves (b).

For (c), \cref{lem:decoder}(a) shows that every output of $\Dec_\cA$ has the properties defining $\cT_\all$, so $\cT_\cA\subseteq\cT_\all$. For the size bound, note that an element of $\cT_\all$ is the same object as an admissible schedule for all processes $0,\dots,h-1$. If all blocks are hidden, every process reads a hidden block, so \cref{lem:decoder}(c) counts exactly these schedules and gives $|\cT_\all|\le\exp\bigl(\nu\sum_{P=0}^{h-1}\capn_P\bigr)$.\end{proof}

\section{Concentration}\label{app:concentration}

We use three standard inequalities, stated as in their sources. We prove the net lemma, following~\cite{Ver18}.

\begin{lemma}[Hoeffding~{\cite[Theorem~2.8]{BLM13}}]\label{lem:hoeffding}
Let $X_1,\dots,X_b$ be independent random variables such that $\underline x_a\le X_a\le\overline x_a$ almost surely for constants $\underline x_a\le\overline x_a$, and let $S=\sum_a(X_a-\E X_a)$. Then $\P[S\ge t]\le\exp\bigl(-2t^2/\sum_a(\overline x_a-\underline x_a)^2\bigr)$ for every $t>0$.
\end{lemma}

\begin{lemma}[Bernstein~{\cite[Section~2.7, (2.10)]{BLM13}}]\label{lem:bernstein}
Let $X_1,\dots,X_b$ be independent random variables with finite variance such that $X_a\le B$ almost surely for some constant $B>0$, and let $S=\sum_a(X_a-\E X_a)$ and $V=\sum_a\E X_a^2$. Then $\P[S\ge t]\le\exp\bigl(-\frac{t^2}{2(V+Bt/3)}\bigr)$ for every $t>0$.
\end{lemma}

\begin{lemma}[Matrix Chernoff, lower tail~{\cite[Theorem~1.1]{Tro12}}]\label{lem:chernoff}
Let $X_1,\dots,X_b$ be independent random positive semidefinite $c\times c$ matrices whose largest eigenvalue is at most $R$ almost surely, and let $\mu_{\min}$ be the smallest eigenvalue of $\sum_a\E X_a$. Then for every $\varepsilon\in[0,1)$,
\[
\P\Bigl[\lambda_{\min}\Bigl(\sum_aX_a\Bigr)\le(1-\varepsilon)\mu_{\min}\Bigr]\ \le\ c\,\Bigl[\frac{e^{-\varepsilon}}{(1-\varepsilon)^{1-\varepsilon}}\Bigr]^{\mu_{\min}/\score}.
\]
\end{lemma}

Here and below, $\lambda_{\min}$ denotes the smallest eigenvalue, unrelated to the tolerance $\lambda$.

\begin{lemma}[Nets]\label{lem:net}
There is a set $N$ of unit vectors in $\R^c$ with $|N|\le5^c$ such that $\|w\|\le\frac87\max_{v\in N}\langle v,w\rangle$ for every $w\in\R^c$.
\end{lemma}

\begin{proof}
Let $N$ be a maximal set of unit vectors at pairwise distance greater than $\frac12$. The balls of radius $\frac14$ around its points are then disjoint and lie in the ball of radius $\frac54$ around the origin. A ball of radius $r$ in $\R^c$ has $r^c$ times the volume of the unit ball, so comparing volumes gives $|N|\,(\frac14)^c\le(\frac54)^c$, that is, $|N|\le5^c$. For $w\ne0$, maximality means that there exists a $v\in N$ with $\|v-w/\|w\|\|\le\frac12$. Since $v$ and $w/\|w\|$ are unit vectors, $\|v-w/\|w\|\|^2=2-2\langle v,w/\|w\|\rangle$. Solving for the inner product and multiplying by $\|w\|$ gives $\langle v,w\rangle=\bigl(1-\frac12\|v-w/\|w\|\|^2\bigr)\|w\|\ge\bigl(1-\frac18\bigr)\|w\|=\frac78\|w\|$, that is, $\|w\|\le\frac87\langle v,w\rangle$. For $w=0$ the claim holds trivially.
\end{proof}

\begin{proof}[Proof of \cref{lem:reference}]
For $z\in S_0$ let $X_z=\frac1b\Sigma_U^{-1/2}\bigl(u(z)u(z)^\top+I\bigr)\Sigma_U^{-1/2}$. These are $b$ independent positive semidefinite matrices with $\sum_zX_z=\Sigma_U^{-1/2}\gram_U\Sigma_U^{-1/2}$ and $\sum_z\E X_z=I$. Since $\Sigma_U\succeq I$, we have $\Sigma_U^{-1}\preceq I$. For a unit vector $x$, the vector $y=\Sigma_U^{-1/2}x$ thus satisfies $\|y\|\le1$. By the Cauchy--Schwarz inequality, $x^\top X_zx=\frac1b\bigl(\langle u(z),y\rangle^2+\|y\|^2\bigr)\le\frac1b\bigl(\|u(z)\|^2+1\bigr)\|y\|^2\le(\|u(z)\|^2+1)/b$. So the largest eigenvalue of each $X_z$ is at most $(\|u(z)\|^2+1)/b\le(c+1)/b$, because the $c$ entries of $u(z)$ lie in $[0,1]$. \Cref{lem:chernoff} with $\mu_{\min}=1$, $\score=(c+1)/b$ and $\varepsilon=\frac12$ gives
\[
\P\Bigl[\lambda_{\min}\bigl(\Sigma_U^{-1/2}\gram_U\Sigma_U^{-1/2}\bigr)\le\tfrac12\Bigr]\ \le\ c\,\bigl(\sqrt2\,e^{-1/2}\bigr)^{b/(c+1)}=c\,e^{-\frac{1-\log2}{2}\cdot\frac b{c+1}}\ \le\ c\,e^{-b/(7(c+1))},
\]
where the last step uses $\frac{1-\log2}2\ge\frac17$, which holds because $\log2<0.7<\frac57$. Moreover, since $x^\top\Sigma_U^{-1/2}A\Sigma_U^{-1/2}x=(\Sigma_U^{-1/2}x)^\top A(\Sigma_U^{-1/2}x)$ and $\Sigma_U^{-1/2}$ is invertible, a symmetric matrix $A$ is positive semidefinite exactly when $\Sigma_U^{-1/2}A\Sigma_U^{-1/2}$ is. With $A=\gram_U-\frac12\Sigma_U$, $\gram_U\succeq\frac12\Sigma_U$ thus holds exactly when $\Sigma_U^{-1/2}\gram_U\Sigma_U^{-1/2}\succeq\frac12I$, that is, when $\lambda_{\min}\bigl(\Sigma_U^{-1/2}\gram_U\Sigma_U^{-1/2}\bigr)\ge\frac12$.
\end{proof}

\begin{proof}[Proof of \cref{lem:energy}]
Since $\gram_U\succeq\frac12\Sigma_U$, we have $\gram_U^{-1}\preceq2\Sigma_U^{-1}$, so $\cE_i(U)=\frac12\Delta_U^\top \gram_U^{-1}\Delta_U\le\|w\|^2$ with $w=\Sigma_U^{-1/2}\Delta_U$. Pair the points of the two blocks, $z_a\in S_i$ and $z'_a\in S_{i+1}$ for $a=1,\dots,b$. Then $w=\frac1b\sum_aZ_a$ with $Z_a=\Sigma_U^{-1/2}\bigl(u(z'_a)-u(z_a)\bigr)$. The $Z_a$ are independent and centred. Since $\Sigma_U\succeq I$, we have $\Sigma_U^{-1}\preceq I$, so $\|\Sigma_U^{-1/2}y\|^2=y^\top\Sigma_U^{-1}y\le\|y\|^2$ for every $y\in\R^c$. The $c$ entries of $u(z'_a)-u(z_a)$ lie in $[-1,1]$, so $\|Z_a\|\le\|u(z'_a)-u(z_a)\|\le\sqrt c$. The covariance of $u(z')-u(z)$ is $2\,\mathrm{Cov}_D(u)\preceq2\,\E_D[uu^\top]\preceq2\Sigma_U$, so $\E Z_aZ_a^\top\preceq2I$.

Fix a unit vector $v$. The variables $\langle v,Z_a\rangle$ are centred, bounded by $\sqrt c$, and have variance $\E\langle v,Z_a\rangle^2=v^\top\E[Z_aZ_a^\top]\,v\le2$. So \cref{lem:bernstein} applies to $X_a=\langle v,Z_a\rangle$ with $B=\sqrt c$. Since the $X_a$ are centred, $S=\sum_a\langle v,Z_a\rangle$ and $V=\sum_a\E X_a^2\le2b$. The bound of \cref{lem:bernstein} is nondecreasing in $V$, so we may replace $V$ by $2b$. Taking $t=b\sqrt c\,\lambda/4$ gives
\[
\P\Bigl[\sum_a\langle v,Z_a\rangle\ge t\Bigr]\ \le\ \exp\Bigl(-\frac{t^2}{2(2b+\sqrt c\,t/3)}\Bigr)\ \le\ \exp\Bigl(-\frac{bc\lambda^2}{72}\Bigr),
\]
because $c\lambda\le\frac12$ gives $\sqrt c\,t/3=bc\lambda/12\le b/4$, so the denominator is at most $2(2b+b/4)=\frac92b$, and $t^2/(\frac92b)=\frac{b^2c\lambda^2}{16}\cdot\frac2{9b}=\frac{bc\lambda^2}{72}$. 

Now, let $N$ be the net of \cref{lem:net}. If $\|w\|\ge\sqrt c\,\lambda/2$, \cref{lem:net} gives some $v\in N$ attaining $\max_{v'\in N}\langle v',w\rangle\ge\frac78\|w\|$, so $\langle v,w\rangle\ge\frac78\cdot\frac{\sqrt c\,\lambda}2=\frac7{16}\sqrt c\,\lambda\ge\sqrt c\,\lambda/4$, that is, $\sum_a\langle v,Z_a\rangle=b\langle v,w\rangle\ge b\sqrt c\,\lambda/4=t$. So the event $\|w\|^2\ge c\lambda^2/4$ is contained in the union of the events $\sum_a\langle v,Z_a\rangle\ge t$. A union bound over $N$, combined with $5^c\le e^{2c}$, as $\log5<2$, give $\P[\|w\|^2\ge c\lambda^2/4]\le5^ce^{-bc\lambda^2/72}\le e^{-c(b\lambda^2/72-2)}$.
\end{proof}

\section{Parameter inequalities}\label{app:parameters}
\begin{lemma}[Grid size]\label{lem:grid}
In the non-trivial case, $1/\lambda\le\sqrt n/42$, $\Mgrid=|\grid|\le\sqrt n$, and $\nu\le\log(3kn)\le\log(60knh/\beta)$.
\end{lemma}

\begin{proof}
Since $\log(60knh/\beta)\ge\log120>4$ and $b\le n$, we have $\lambda=21\sqrt{\log(60knh/\beta)/b}\ge42/\sqrt n$. Hence $\Mgrid\le8/\lambda+1\le8\sqrt n/42+1\le\sqrt n$, because $n\ge3$. Finally, $\nu=\log(1+2k\Mgrid)\le\log(3k\sqrt n)\le\log(3kn)\le\log(60knh/\beta)$.
\end{proof}

\begin{lemma}[Reference-block union bound]\label{lem:refcount}
In the non-trivial case, $(h-1)\,\capn_1\,e^{(2\capn_0+h)\nu-b/(7(\capn_1+1))}\le\beta/3$.
\end{lemma}

\begin{proof}
Write $\Lambda=\log(60knh/\beta)$, so that $b\lambda^2=441\Lambda$. Since $h\ge2$ and $(h+1)\lambda<\frac12$, we have $\lambda<1/6$ and $h<1/(2\lambda)$. Together with $\capn_0=\min\{k,\lfloor1/\lambda\rfloor\}\le1/\lambda$, this gives $2\capn_0+h\le5/(2\lambda)$. Since $\capn_1\le1/(2\lambda)$ by \cref{lem:basic} and $1/\lambda\le\sqrt n/42$ by \cref{lem:grid}, we get $(h-1)\capn_1\le1/(4\lambda^2)\le n$, so $\log(3(h-1)\capn_1/\beta)\le\Lambda\le\Lambda/(6\lambda)$. With $\nu\le\Lambda=\log(60knh/\beta)$ from \cref{lem:grid},
\[
(2\capn_0+h)\nu+\log\frac{3(h-1)\capn_1}\beta\ \le\ \frac52\cdot\frac\Lambda\lambda+\frac16\cdot\frac\Lambda\lambda\ <\ \frac{3\Lambda}\lambda .
\]
On the other hand, $\capn_1+1\le\frac1{2\lambda}+\frac1{6\lambda}=\frac2{3\lambda}$, so $\frac b{7(\capn_1+1)}\ge\frac{3b\lambda}{14}=\frac{189}2\cdot\frac\Lambda\lambda$, which is larger. Taking exponentials proves the claim.
\end{proof}

\begin{lemma}[Pair union bound]\label{lem:paircount}
In the non-trivial case, $e^{6\capn_i\nu-\capn_i(b\lambda^2/72-2)}\le\beta/(3h)$ for every $1\le i\le h-1$.
\end{lemma}

\begin{proof}
Since $\capn_i\ge1$ by \cref{lem:basic}, it suffices that $6\nu+2-b\lambda^2/72\le\log\frac\beta{3h}$. Now $b\lambda^2/72=\frac{441}{72}\log\frac{60knh}\beta\ge6\log\frac{60knh}\beta$ and $\nu\le\log(3kn)$ by \cref{lem:grid}, so
\[
6\nu+2-\frac{b\lambda^2}{72}\ \le\ 6\log(3kn)+2-6\log\frac{60knh}\beta\ =\ 2+6\log\frac\beta{20h}\ \le\ \log\frac\beta{20h}\ \le\ \log\frac\beta{3h},
\]
where the second-to-last step holds because $-5\log\frac{\beta}{20h} =  5\log\frac{20h}\beta\ge5\log40>2$.
\end{proof}

\section{The explicit constant}\label{app:constant}

\begin{lemma}[Explicit constant]\label{lem:constant}
Let $h$ and $\lambda$ be the parameters of \cref{alg:cascade}, let $m=\min(k,n)+1$, and let
\[
B=(\log m)^{3/2}\sqrt{\frac{\log(2kn/\beta)}{n}}
\]
be the rate in \cref{thm:main}. Then $(h+1)\lambda\le535B$. In particular, \cref{thm:main} holds with $C=535$.
\end{lemma}

\begin{proof}
Let $\Lambda=\log(60knh/\beta)$. We first show that
\begin{equation}\label{eq:factors}
h+1\ \le\ 3\log_2m\qquad\text{and}\qquad\Lambda\ \le\ 4\log(2kn/\beta).
\end{equation}
Recall that $h=\max\{2,\lceil\log_4(m-1)\rceil+1\}$, where $m-1=\min(k,n)$. If $h=2$, the first bound holds because $m\ge2$. If $h\ge3$, then $m-1>4^{h-2}$, so $\log_2m>2h-4\ge(h+1)/3$. For the second bound, recall that $n\ge3$ and $h\le n$. With $x=2kn/\beta\geq 2n$, we get $60knh/\beta=30hx\le30nx\le x^4$, as $x^3\ge 8n^3\ge30n$.

Since $b\ge1$, we have $b=\lfloor n/(h+1)\rfloor\ge n/(2(h+1))$, and \eqref{eq:factors} with $\log_2m=\log m/\log2$ gives
\[
(h+1)\lambda=21(h+1)\sqrt{\Lambda/b}\ \le\ 21\sqrt2\,(h+1)^{3/2}\sqrt{\Lambda/n}\ \le\ 42\sqrt2\,\Bigl(\frac3{\log2}\Bigr)^{3/2}B\ <\ 535B.
\]

Following the proof of \cref{thm:main}, these bounds give the theorem with $C=535$, as the error is at most $(h+1)\lambda\le535B$.
\end{proof}

\section{The reduction for adaptive queries}\label{app:ada}

The proof of \cref{cor:ada} follows Hardt's reduction~\cite[Section~3]{Har17}, with two changes. First, the leaderboard error must be at most half the stopping margin, not equal to it as in~\cite[Theorem~3.3]{Har17}. Otherwise, a drop in the score by the margin could come from the slack in the leaderboard guarantee rather than from the latest submission, and would not reveal the answer. Second, we scale queries by $\frac14$ instead of $\frac12$, so that all submitted models take values in $[0,1]$.

\begin{proof}[Proof of \cref{cor:ada}]

\emph{The algorithm.} Let $\varepsilon=\alpha/12\le\frac1{12}$. The algorithm runs the cascade on $S$ with $k=n$ rounds and acts as the analyst. Each round is a single submission to the cascade, and answering one query takes several rounds. The algorithm turns each query $q_\ell$ into a sequence of shifted models, submits them to the cascade, and uses the published scores to compute its answer. 

In detail, call a score $c$ \emph{in range} if $\frac14+4\varepsilon\le c\le\frac34$, and let $i_{\max}=\lfloor\frac1{4\varepsilon}\rfloor+4$. The algorithm proceeds in three steps.
\begin{enumerate}
\item \emph{Initialization.} Submit the constant model $\frac34-\varepsilon$.
\item \emph{Answering a query.} Answer the queries one at a time. Let $c$ be the most recently published score, as a query $q$ arrives. If $c$ is in range, submit the shifted models $u_i=\theta_i+q/4$ with shifts $\theta_i=c-i\varepsilon$, for $i=1,\dots,i_{\max}$ in turn. Stop at the first $i$ for which the score $r$ published after $u_i$ satisfies $r<c-2\varepsilon$, and answer $a=4(r-\theta_i)$. If $c$ is not in range, or no such $i$ exists, answer $a=0$.
\item \emph{Padding.} \Cref{thm:main} concerns runs of exactly $k=n$ rounds. Once all queries are answered, submit the constant model $\frac34-\varepsilon$ in every remaining round. 
\end{enumerate}

\emph{Validity.} Before analysing the answers, we check that the algorithm is a valid analyst for the cascade. First, the shifted models $u_i$ take values in $[0,1]$. For the upper end, $\theta_1+\frac14\le c+\frac14\le1$. For the lower end, $i_{\max}\varepsilon\le\frac14+4\varepsilon$ gives $\theta_{i_{\max}}\ge c-\frac14-4\varepsilon\ge0$. Second, the run fits within $n$ rounds. There are $\lfloor1/\alpha\rfloor$ queries, each using at most $i_{\max}\le\frac1{4\varepsilon}+4=\frac3\alpha+4$ rounds, so at most $1+\lfloor1/\alpha\rfloor i_{\max}\le1+\frac1\alpha(\frac3\alpha+4)\le\frac1{\alpha^2}+\frac1\alpha(\frac3\alpha+\frac4\alpha)=\frac8{\alpha^2}$ rounds are used. This is at most $n$ because $\alpha=C'(\log n)^{3/2}\sqrt{\log(n/\beta)/n}\ge C'/\sqrt n$, as $\log(n/\beta)\geq \log n\ge\log3>1$. Third, the submissions depend only on earlier scores and the query analyst's coins. So the algorithm is an analyst in the sense of \cref{sec:setting}, and \cref{thm:main} applies. The algorithm is deterministic, since the cascade is, and the procedure uses no randomness of its own.

\emph{The leaderboard guarantee.} Since the cascade runs with $k=n$ rounds, $m=n+1$. For $n\ge3$, we have $\log(n+1)\le2\log n$ and $\log(2n^2/\beta)\le3\log(n/\beta)$, where the latter holds because $2n^2/\beta\le(n/\beta)^3$ is equivalent to $2\beta^2\le n$. Hence \cref{thm:main}, with the constant $C=535$ of \cref{lem:constant}, shows that with probability at least $1-\beta$ the leaderboard error is at most
\[
535\,(\log(n+1))^{3/2}\sqrt{\frac{\log(2n^2/\beta)}n}\ \le\ 535\cdot2^{3/2}\sqrt3\,(\log n)^{3/2}\sqrt{\frac{\log(n/\beta)}n}\ \le\ \varepsilon,
\]
where the last step uses $12\cdot535\cdot2^{3/2}\sqrt3=12840\sqrt6\approx31451<32000=C'$. We show that every query is answered accurately on this event. Writing $M(t)$ for the smallest risk of all models submitted through round $t$, the proof uses only that
\begin{equation}\label{eq:lb-guarantee}
|\score_t-M(t)|\ \le\ \varepsilon\qquad\text{for every round }t.
\end{equation}

\emph{Queries in range are accurate.} Consider a query $q$ answered from a score $c$ in range, so that the algorithm submits the shifted models of step~2, and let $M$ be the smallest risk of all models submitted before it. Since $c$ is the most recently published score, \eqref{eq:lb-guarantee} gives $M\ge c-\varepsilon$. The risks $\risk_D(u_i)=\theta_i+\E_Dq/4$ decrease in $i$, so after the submission of $u_i$ the smallest risk of all models submitted so far is $M_i=\min\{M,\risk_D(u_i)\}$.

We first show that the procedure's answer is accurate. Suppose that the score $r$ published after $u_i$ satisfies $r<c-2\varepsilon$. By \eqref{eq:lb-guarantee}, $M_i\le r+\varepsilon<c-\varepsilon\le M$, so $M_i=\min\{M,\risk_D(u_i)\}=\risk_D(u_i)$. Applying \eqref{eq:lb-guarantee} again gives $|r-\risk_D(u_i)|\le\varepsilon$, and hence
\[
|a-\E_Dq|\ =\ |4(r-\theta_i)-\E_Dq|\ =\ 4\bigl|r-(\theta_i+\E_Dq/4)\bigr|\ =\ 4|r-\risk_D(u_i)|\ \le\ 4\varepsilon\ \le\ \alpha .
\]

Second, such a score appears. Since $\risk_D(u_i)\le\theta_i+\frac14$ and $i_{\max}\varepsilon=(\lfloor\frac1{4\varepsilon}\rfloor+4)\varepsilon>\frac14+3\varepsilon$, we have $\risk_D(u_{i_{\max}})\le c-i_{\max}\varepsilon+\frac14<c-3\varepsilon$. So the score after $u_{i_{\max}}$ is at most $M_{i_{\max}}+\varepsilon<c-2\varepsilon$.

\emph{Scores stay in range.} The algorithm submits shifted models only for queries answered from a score $c$ in range, that is, with $\frac14+4\varepsilon\le c\le\frac34$, and answers $0$ to any other query. It remains to show that every query $\ell\le\lfloor1/\alpha\rfloor$ is answered from a score in range.

For the upper bound, the initialization step submits the constant model $\frac34-\varepsilon$, so from then on the smallest risk is at most $\frac34-\varepsilon$. By \eqref{eq:lb-guarantee}, every later score is at most $\frac34$.

For the lower bound, we first show that a query answered from a score $c$ in range lowers the score by at most $5\varepsilon$, that is, $r\ge c-5\varepsilon$, with the notation of the previous step and with $i$ the index at which the procedure stops. To this end, we bound the risk of $u_i$ by $\risk_D(u_i)\ge c-4\varepsilon$. If $i=1$, then $\risk_D(u_1)\ge\theta_1=c-\varepsilon$. If $i\ge2$, the procedure did not stop after $u_{i-1}$, so the score $r'$ published after $u_{i-1}$ satisfies $r'\ge c-2\varepsilon$. By \eqref{eq:lb-guarantee}, $\risk_D(u_{i-1})\ge\min\{M,\risk_D(u_{i-1})\}=M_{i-1}\ge r'-\varepsilon\ge c-3\varepsilon$, so $\risk_D(u_i)=\risk_D(u_{i-1})-\varepsilon\ge c-4\varepsilon$. Hence $M_i=\min\{M,\risk_D(u_i)\}\ge c-4\varepsilon$, and $r\ge M_i-\varepsilon\ge c-5\varepsilon$.

We now use induction on $\ell$. By \eqref{eq:lb-guarantee}, the score published after the initialization step is at least $\frac34-2\varepsilon$. Suppose that queries $1,\dots,\ell-1$ were answered from scores in range. By the bound just shown, each of them lowered the score by at most $5\varepsilon$. Since $\ell\le1/\alpha=1/(12\varepsilon)$, the score before query $\ell$ is therefore at least
\[
\tfrac34-2\varepsilon-5\varepsilon(\ell-1)\ \ge\ \tfrac34-2\varepsilon-\tfrac5{12}+5\varepsilon\ =\ \tfrac13+3\varepsilon\ \ge\ \tfrac14+4\varepsilon ,
\]
where the last step uses $\varepsilon\le\frac1{12}$. So query $\ell$ is also answered from a score in range, which completes the induction and the proof.
\end{proof}

\section{Lower bounds for adaptive queries}\label{app:lower}

\paragraph{The lower bound of~\cite{NSSSU18}.} Their Corollary~3.2, used in \cref{sec:ada}, is stated for $[-1,1]$-valued queries. Answering such a query $q$ by $2a-1$, where $a$ answers $(1+q)/2$, doubles all deviations, so their condition holds with $\varepsilon=4\alpha$ when ours holds with $\varepsilon=2\alpha$. Their range condition therefore reads $\sqrt{C_{\mathrm N}\log n/n}\le4\alpha\le c_{\mathrm N}$ for absolute constants $C_{\mathrm N},c_{\mathrm N}>0$. For $\alpha=\Theta(\log^2n/\sqrt n)$, as in \cref{sec:ada}, both inequalities hold for large $n$.

\paragraph{Lyu and Talwar.} We use the numbering and notation of Lyu and Talwar~\cite{LT24}, with a domain of size $N$ and $\Mgrid$ queries. Under conditions relating $N$, $\Mgrid$ and $\alpha$, their Theorem~12 shows that for some $n=\Theta\bigl(\sqrt{\log N}\,\log \Mgrid/(\alpha^2\log(1/\alpha))\bigr)$, no algorithm with $n$ samples answers $\Mgrid$ adaptively chosen statistical queries with population error $\alpha$. Its proof requires $\Mgrid=\Omega(1/\alpha^2)$ (see their Proposition~5 and the parameter setting before it). Hence the bound is $\Omega(1/\alpha^2)$, but the theorem does not apply to $M=k'\le1/\alpha$ queries.

\clearpage
\bibliographystyle{alpha}
\bibliography{references}

\end{document}